%% file: main.tex
\documentclass[10pt,twocolumn,letterpaper]{article}
\usepackage[pagenumbers]{cvpr}
\input{preamble}

\title{ConvNets Beat Transformers in Parameter-Matched Looped Vision Models}

\author{Chaohao Yang\footnotemark[1] \qquad Jin Hong Moon \qquad Anand Bhattad\footnotemark[1]  \\[5pt]
Johns Hopkins University \\[5pt] 
Project page: \href{https://looped-convnext.github.io/}{ https://looped-convnext.github.io/}}
\begin{document}
\twocolumn[{%
\renewcommand\twocolumn[1][]{#1}%
\maketitle
\vspace{-1.85em}
\includegraphics[width=\linewidth]
{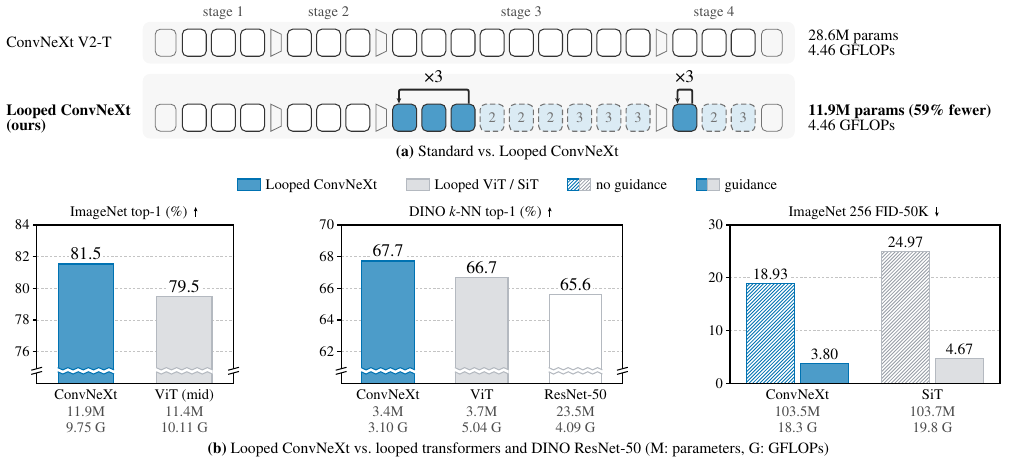}
\vspace{-20pt}
\captionof{figure}{\textbf{Looped ConvNeXt outperforms looped Transformers in image recognition, self-supervised learning, and image generation.}
(a) The dashed boxes show the second and third passes through the blocks in blue.
By looping just stages~3 and~4, we match the unfolded depth and FLOPs of ConvNeXt~V2-T with 59\% fewer parameters.
(b) At roughly 10 GFLOPs per image, \method{} in four passes outperforms our strongest looped ViT in six by 2.03 percentage points in ImageNet top-1 accuracy.
Under DINO, \method{} achieves higher $k$-NN accuracy with 38\% fewer FLOPs.
For generation, both models make four passes through their respective loops (three blocks for ConvNeXt, six for SiT).
ConvNeXt achieves lower FID both without guidance (18.93 vs.\ 24.97) and with guidance at $w=1.75$ (3.80 vs.\ 4.67).
M denotes millions of parameters and G denotes GFLOPs.}
    \label{fig:teaser}
    \vspace{3mm}}]
\renewcommand{\thefootnote}{\fnsymbol{footnote}}
\footnotetext[1]{Chaohao and Anand contributed equally.}
\renewcommand{\thefootnote}{\arabic{footnote}}
\begin{abstract}
\textbf{Do looped vision models need self-attention?} No.
One of the longstanding limitations of convolution is its local receptive field.
While global self-attention allows distant parts of an image to interact in a single layer, a conventional ConvNet typically requires many layers to do the same.
Looping offers a simple solution. By repeatedly applying the same local filters, the receptive field grows with every pass, with no additional layers or parameters.
We introduce \method{}, a ConvNeXt~V2 backbone in which we choose, stage by stage, how many distinct blocks to learn and how often to apply them.
At comparable parameter counts, \method{} outperforms the strongest ViT we evaluate on ImageNet-1K at every pass count from one to six.
At roughly 10 GFLOPs per image, our 12M-parameter model achieves 81.53\% top-1 accuracy, compared with 79.50\% for the looped ViT.
Under DINO self-supervision, our 3.39M-parameter backbone achieves higher $k$-NN accuracy (67.72\% vs.\ 66.66\%) with 38\% fewer inference FLOPs.
For class-conditional ImageNet generation at $256{\times}256$,
our 104M-parameter ConvNeXt outperforms a
parameter-matched three-block looped SiT both without classifier-free guidance (18.93 vs.\ 24.97) and with guidance (3.80 vs.\ 4.67).
\vspace{-10pt}
\end{abstract}

\begin{figure*}[t!]
    \centering
    \includegraphics[width=\linewidth]{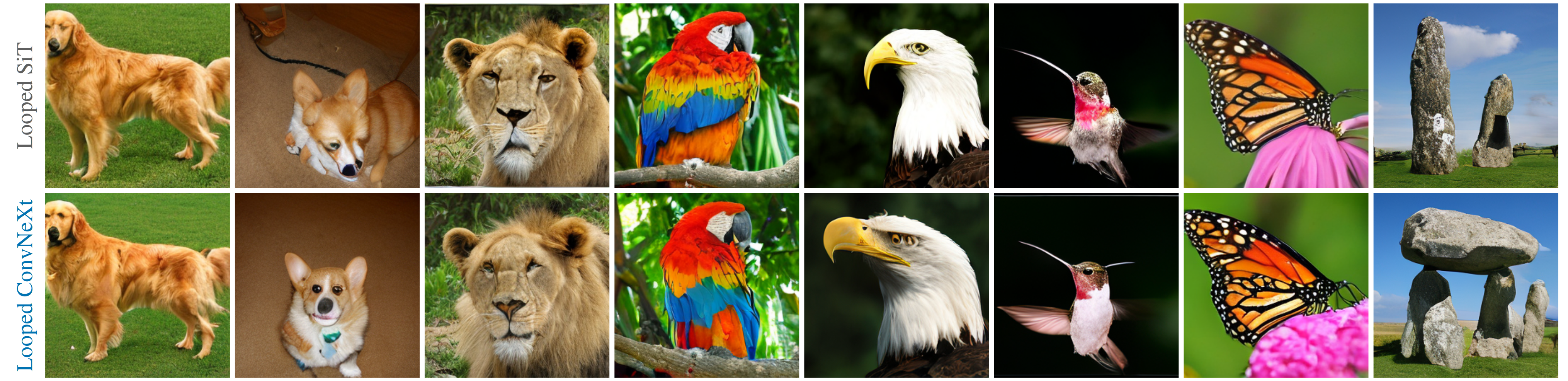}
    \caption{\textbf{Selected samples of the two generators of Fig.~\ref{fig:teaser}}, Looped SiT above and Looped ConvNeXt below: our Looped ConvNeXt (103.5M parameters, 18.3\,GFLOPs) and a Looped SiT (100.4M parameters, 19.8\,GFLOPs;), both best-performing models trained on ImageNet 256 for 800K iterations for respective architectures. Within a column both use the same class and initial noise. Guidance $w{=}3.0$ for both models. Notice how closely the two butterflies match in column seven,
down to the tilt of their wings.
Now look at the antennae and the fine black markings on
the lower wing, both less distinct in the SiT sample.
The difference is more striking in column two, where
the snout of SiT's corgi appears to split in two.
\label{fig:samples}}
\vspace{-10pt}
\end{figure*}
\section{Introduction}
\label{sec:intro}
Scaling vision models has largely meant scaling their parameter count.
But does every block in a deep network need its own weights?
By looping a sequence of blocks, we can reduce the number of parameters while keeping the network's unfolded depth and forward FLOPs fixed.

The idea of reusing parameters across depth has a long history in computer vision, motivated both by computational considerations and by recurrent processing in biological vision~\cite{liang2015rcnn,kim2016drcn,linsley2018hgru,kubilius2019cornet,kreiman2020beyond}.
More recently, work on looped Transformers has revived interest in this idea across language and vision~\cite{dehghani2019universal,saunshi2025latent,geiping2025recurrent,zhu2025ouro,shen2022sret,byra2026bvit,shu2026loopvit,lee2026softmor,burzio2026dejaview,kwak2026solv3r}.
One advantage of global self-attention over convolution is that it lets distant parts of an image interact in a single step.
A convolution is local, but each application of the same filter lets a unit draw on a larger neighborhood.
If we are going to make several passes anyway, \emph{is self-attention still the right building block for iterative visual computation?}

We introduce \method{}, a ConvNeXt~V2 backbone in which we choose, stage by stage, how many distinct blocks to learn and how often to apply them.
Each stage~$s$ learns a sequence of $d_s$ distinct blocks and applies it $r_s$ times, giving an unfolded depth of $e_s=d_s r_s$.
We call one application of this sequence a \emph{pass}.

Consider ConvNeXt~V2-Tiny~\cite{woo2023convnextv2}.
It has 18 blocks, nine of them in stage~3.
In \cref{fig:teaser}a, we keep all six blocks in the first two stages distinct.
For the nine block executions in stage~3, we could learn nine distinct blocks or repeat one block nine times.
We do something in between and apply a sequence of three distinct blocks three times.
In stage~4, we learn a single block and apply it three times.
We still execute 18 blocks, but learn only ten.
This preserves the unfolded depth and forward FLOPs of ConvNeXt~V2-Tiny while reducing its parameter count by nearly 60\%, from 28.6M to 11.87M.

How competitive is this much smaller ConvNet?
On ImageNet-1K, it reaches 80.95\% top-1 accuracy at 4.46 GFLOPs per image.
Our strongest looped ViT, a six-block variant of ViT-5~\cite{wang2026vit5} with 11.40M parameters, reaches 79.50\% in six passes at 10.11 GFLOPs per image.
Our ten-block ConvNet is already more accurate with \emph{less than half the FLOPs} (\cref{tab:transformers,tab:capacity}).
At the same batch size, the ViT would have to sustain more than twice the ConvNet's effective FLOP rate on the same GPU to match its inference time. Keeping the same allocation of ten distinct blocks, we train six models with one to six passes through \emph{every} stage.
Even our two-pass ConvNet outperforms the six-pass ViT.
At roughly the same FLOP budget as the ViT, \method{} reaches 81.53\% in four passes (9.75 GFLOPs per image, \cref{fig:teaser}b).

\looseness=-1 The advantage extends beyond supervised classification.
After 300 epochs of DINO self-supervision~\cite{dino}, our 3.39M-parameter backbone achieves higher $k$-NN accuracy than a looped ViT (67.72\% vs.\ 66.66\%) with 38\% fewer inference FLOPs.
For class-conditional flow matching on ImageNet at $256{\times}256$, we give \method{} and looped SiT~\cite{sit} the same hourglass layout.
At roughly 19 GFLOPs per denoiser evaluation, \method{} achieves lower FID both without classifier-free guidance (18.93 vs.\ 24.97) and with guidance tuned separately for each model (3.80 vs.\ 4.67).

\smallskip
\noindent\textbf{Our contributions and findings.}
\begin{enumerate}
  \setlength{\itemsep}{3pt}
  \setlength{\parsep}{0pt}

  \item \textbf{At comparable parameter counts, \method{}
  outperforms looped Transformers in image recognition,
  self-supervised learning, and image generation.}
  On ImageNet-1K, ConvNeXt starts ahead even before we
  repeat a single block and remains ahead at every matched
  pass count from one to six.
  The gap over the stronger ViT-5 variant is 2.36 percentage
  points at three passes and 2.05 at six
  (\cref{tab:transformers}).

  \item \textbf{Both the number of distinct blocks and
  the number of passes matter.}
  At fixed parameter count, going from one to six passes
  per stage improves top-1 accuracy by 1.93 percentage points.
  Four passes already give us nearly all of this gain,
  coming within 0.02 points of six passes with 32.9\%
  fewer inference FLOPs.
  Conversely, at fixed unfolded depth and FLOPs, learning
  three blocks and applying them three times in stage~3
  outperforms applying a single block nine times by
  1.08 points (\cref{tab:capacity}).

  \item \textbf{We can change the number of passes
  after training.}
  Skipping one of six passes through stage~3 of our
  smallest classifier saves 10.7\% of inference FLOPs
  for a drop of just 0.04 points in top-1 accuracy,
  without retraining.
  Our six-pass DINO model retains nearly the same $k$-NN
  accuracy when we run it for eight passes
  (\cref{sec:inference_passes}).

  \item \textbf{We can introduce loops for the first
  time during fine-tuning.}
  Starting from public FCMAE-pretrained ConvNeXt~V2
  encoders~\cite{woo2023convnextv2}, we repeat all four
  stages in Atto and Tiny and just the last two in Nano.
  These schedules improve on the published accuracy at
  all three scales without adding parameters
  (\cref{tab:fcmae}).
\item \textbf{We systematically analyze the representations
learned by looped ConvNets.}
We find that successive passes widen the effective
receptive field in both backbones (\cref{sec:receptive_fields}).
Yet at every matched pass count from two to five,
ConvNeXt is both more accurate and more texture-biased
than ViT-5 (\cref{fig:cue_conflict}).
Under DINO, our 3.4M-parameter ConvNet picks out
corresponding parts across photographs, statues, and toys
without self-attention (\cref{fig:dino_pca}).
\end{enumerate}

\section{Related work}
\label{sec:related}

\vspace{2mm}\noindent\textbf{Local computation and spatial reach.}
The idea of gathering information over increasingly larger
regions of an image by repeatedly applying local operations
dates back to early work on digital image processing~\cite{rosenfeld1966sequential},
stereo correspondence~\cite{marr1976cooperative}, and optical
flow~\cite{horn1981determining}.

A related observation comes from human vision.
Jolicoeur et al.~\cite{jolicoeur1986curve} held the straight-line
distance between two marks fixed and varied their separation
along a curve.
The longer the path between the marks, the longer it took
observers to confirm that both lay on the same curve.
Roelfsema and Singer~\cite{roelfsema1998detecting} proposed
that a recurrent circuit could solve this problem by
propagating a label along the curve.
In cat primary visual cortex, Bringuier et al.~
\cite{bringuier1999horizontal} found that stimuli farther
from the center of a neuron's receptive field evoked
later subthreshold responses.

\vspace{2mm}\noindent\textbf{Recurrent ConvNets.}
Liang and Hu~\cite{liang2015rcnn} observed that each recurrent
update lets a unit in a ConvNet draw on a larger neighborhood.
For image super-resolution, Kim et al.~\cite{kim2016drcn}
applied the same convolution up to 16 times.
Recurrence has also been used to build compact residual
networks~\cite{liao2016bridging,boulch2017sharesnet,
leroux2018iamnn,tai2017drrn} and to model object
recognition~\cite{nayebi2018convrnn,kubilius2019cornet,
spoerer2020rcnn} and long-range perceptual grouping~
\cite{linsley2018hgru,linsley2020circuits,kreiman2020beyond}.

But how much do distant pixels actually influence a unit's
response?
Luo et al.~\cite{luo2016effective} showed that the effective
receptive field can be much smaller than the theoretical one.
Others have studied how it varies with network
depth~\cite{raghu2021vision} and kernel size~\cite{ding2022replknet}.
We study how it changes when we repeatedly apply the same
blocks, keeping their weights fixed.
Of particular interest is the comparison with a looped ViT,
whose theoretical receptive field already spans the entire
image after a single pass.

\vspace{2mm}\noindent\textbf{Which blocks to share.}
In ResNet~\cite{he2016resnet}, ViT~\cite{dosovitskiy2021vit}, and DeiT~\cite{touvron2021deit}, each block learns its own weights. When Savarese and Maire~\cite{savarese2019implicitly} let a ConvNet learn which weights to share, they found that recurrent patterns emerged on their own. SPIN~\cite{lin2022spin} studies how to arrange shared blocks in isotropic networks.
Given three blocks, for instance, we could repeat each in turn ($\mathrm{AAABBBCCC}$) or repeat the entire sequence ($\mathrm{ABCABCABC}$). Within each stage of ConvNeXt~V2~\cite{liu2022convnext,woo2023convnextv2}, we use the latter, which SPIN calls \emph{strided} sharing.

How many distinct blocks should we learn for those nine applications? In concurrent work, Ivars Grimalt~\cite{ivarsgrimalt2026euler} compares nine distinct blocks in stage~3 of ConvNeXt-T with one block applied nine times. Schroeder~\cite{schroeder2026compact} explores sharing one or two blocks in EfficientNet. Recursive CLIP~\cite{mazurek2026recursiveclip} trades distinct Transformer blocks for repeats at fixed depth.
In ConvNeXt, we can make this choice separately at each resolution. Reusing a block in the last stage saves far more parameters than reusing one in the first. We vary the number of distinct blocks at fixed FLOPs and the number of passes at a fixed parameter count.

\vspace{2mm}\noindent\textbf{Looped Transformers.}
Sharing weights across depth allows Transformers to use fewer parameters~\cite{lan2020albert} or spend more computation on a given input~\cite{dehghani2019universal,saunshi2025latent,geiping2025recurrent,zhu2025ouro}.
In vision, SReT~\cite{shen2022sret} applies recursive attention within a spatial pyramid, bViT~\cite{byra2026bvit} repeats a single Transformer block, and SoftMoR~\cite{lee2026softmor} learns to combine features across passes.
We compare looped ConvNeXt~V2 and looped ViT-5~\cite{wang2026vit5} at similar parameter counts, first at the same number of passes and then at comparable inference cost.

In its distillation experiments, reViT~\cite{bulat2026one} trains a recurrent Transformer to reproduce features from a pretrained DINOv2 teacher~\cite{oquab2024dinov2}. We train both \mbox{ConvNeXt} and ViT from scratch with DINO~\cite{dino}. As in BYOL~\cite{grill2020byol}, we update the teacher with an exponential moving average of the student's weights. In our experiments, the student and teacher have the same looped architecture.

\vspace{2mm}\noindent\textbf{Changing the number of passes.}
Adaptive computation lets a network choose how many updates to make for each example, location, or token~\cite{graves2016act,figurnov2017sact,bae2025mor}. LoopFormer~\cite{jeddi2026loopformer} trains a single model to run at several depths.
Fixed-Point Reasoners~\cite{movahedi2026fprm} use convergence of the hidden state to decide when to stop. QRR~\cite{park2026qrr} tests for convergence in a quotient space that factors out phase rotations of individual tokens. Extra iterations can undo a correct prediction~\cite{schwarzschild2021can,bansal2022end,shu2026loopvit,wang2026loopsight} or degrade a 3D reconstruction~\cite{burzio2026dejaview,kwak2026solv3r}.
One way to stabilize recurrent visual circuits is to encourage their updates to be contractive~\cite{linsley2020crbp,goetschalckx2023rt}. Deep equilibrium models solve for a fixed point directly~\cite{bai2019deq,bai2020mdeq}. We train each classifier at a single depth without a convergence penalty. If we stop a pass early or run a few passes longer, how much does accuracy change?

\vspace{2mm}\noindent\textbf{Looping a pretrained network.}
Adapters allow pretrained language models to reuse layers across depth~\cite{bae2025relaxed,mcleish2025retrofitting}. Recirculation~\cite{mozer2026recirculation} introduces recurrence at inference while keeping the original model weights frozen.
In vision, LoopDVR~\cite{liang2026loopdvr} compresses a pretrained Transformer by tying weights across layers and learning a separate adapter at each layer. We start with a ConvNeXt~V2 encoder pretrained with FCMAE~\cite{woo2023convnextv2}, a fully convolutional adaptation of masked autoencoding~\cite{he2022mae}. We keep every block and run selected stages twice during fine-tuning and inference. This adds computation without adding parameters.

\vspace{2mm}\noindent\textbf{Image generation.}
DiCo~\cite{ai2025dico} and FCDM~\cite{kwon2026fcdm} show that convolutional denoisers can compete with Diffusion Transformers~\cite{peebles2023dit} at substantially lower cost. Looped-DiT~\cite{chng2026loopeddit} and LiFT~\cite{derakhshani2026lift} repeat Transformer blocks within each denoising step. For our early-exit experiment, we follow ELT~\cite{goyal2026elt} and train intermediate passes to predict the output of the last pass. In our recognition experiments, ConvNeXt operates at several resolutions and the ViT at one. Image generation lets us compare the two on the same $16{\times}16$ grid. We train looped ConvNeXt and looped SiT~\cite{sit} with the same flow-matching recipe~\cite{lipman2023flowmatching}, matching both the number of distinct blocks and the number of passes.

\section{Stage-wise Looped ConvNeXt}
\label{sec:method}

The first and last stages of ConvNeXt~V2-Tiny~\cite{woo2023convnextv2} each have three blocks. Suppose we replace the three blocks in one of these stages with a single block applied three times. In the first stage, we save 0.16M parameters. In the last, we save 9.54M. In either case, the forward FLOPs stay the same.

\subsection{Blocks and passes}
At each stage $s$, we choose how many distinct blocks to learn ($d_s$) and how often to apply their sequence ($r_s$). The unfolded depth is $e_s=d_s r_s$. One pass applies
\begin{equation}
  T_s=B_{s,d_s}\circ\cdots\circ B_{s,1}.
  \label{eq:body}
\end{equation}
Each ConvNeXt~V2 block $B_{s,j}$ preserves the feature shape, so we feed the output of one pass directly into the next.

Let $h_0$ be the input image and $D_s$ the stride-four stem for stage~1 or the downsampling layer thereafter. We apply $D_s$ only once. For passes $t=1,\ldots,r_s$, the recurrence is
\begin{equation}
  z_s^{(0)}=D_s(h_{s-1}),\qquad
  z_s^{(t)}=T_s\bigl(z_s^{(t-1)}\bigr).
  \label{eq:recurrence}
\end{equation}
The stage output is $h_s=z_s^{(r_s)}$. Each block has its own weights, shared only across passes within its stage. For classification, global average pooling, normalization, and a linear head follow the last active stage.

We denote the block counts, pass counts, and unfolded depths by $\vect d$, $\vect r$, and $\vect e=\vect d\odot\vect r$. In \cref{fig:teaser}, $\vect d=(3,3,3,1)$ and $\vect r=(1,1,3,3)$ give $\vect e=(3,3,9,3)$. We thus retain all 18 block applications of ConvNeXt~V2-Tiny with just 10 distinct blocks.

\subsection{Which stages should we loop?}
\label{sec:design}
In a block of width $C$, the two linear layers map $C$ channels to $4C$ and back, using $8C^2$ weights. The $7{\times}7$ depthwise convolution has $49C$ weights. Biases, LayerNorm, and Global Response Normalization add another $16C$ parameters. The parameter count and forward cost on an $H{\times}W$ grid are therefore
\begin{align}
  p(C) &= 8C^2+65C, \label{eq:params}\\
  f(H,W,C) &= HW(8C^2+49C). \label{eq:flops}
\end{align}

\begin{table}[t]
  \centering\small
  \caption{\textbf{Per-block costs at Tiny widths.} For a $224{\times}224$ image, $HWC$ counts the input elements of one block.}
  \vspace{-5pt}
  \label{tab:stagecost}
  \setlength{\tabcolsep}{2.6pt}
  \begin{tabular*}{\linewidth}{@{\extracolsep{\fill}}ccrrrr@{}}
    \toprule
    Stage & Grid & $C$ & Params (M) & $HWC$ & GFLOPs\\
    \midrule
    1 & $56{\times}56$ &  96 & 0.08 & 301,056 & 0.25\\
    2 & $28{\times}28$ & 192 & 0.31 & 150,528 & 0.24\\
    3 & $14{\times}14$ & 384 & 1.20 &  75,264 & 0.23\\
    4 & $7{\times}7$   & 768 & 4.77 &  37,632 & 0.23\\
    \bottomrule
  \end{tabular*}
  \vspace{-10pt}
\end{table}

We count one FLOP per multiply--accumulate in convolutional and linear layers. Halving both spatial dimensions and doubling the width leaves $8HWC^2$ unchanged but quadruples the number of weights in the linear layers. A stage~4 block has nearly $60{\times}$ as many parameters as a stage~1 block for roughly the same FLOPs (\cref{tab:stagecost}).

A stage~1 block takes eight times as many input elements as a stage~4 block. Adding depth early therefore costs more memory when we store activations for backpropagation. At fixed unfolded depth, sharing weights alone leaves the number and size of these activations unchanged.

For a given hierarchy, the stem, transitions, and head contribute fixed costs. Summing over active stages gives
\begin{equation}
  \begin{aligned}
    P &= P_{\mathrm{fixed}}+\sum_s d_s\,p(C_s),\\
    F &= F_{\mathrm{fixed}}+\sum_s d_s r_s\,f(H_s,W_s,C_s).
  \end{aligned}
  \label{eq:budget}
\end{equation}
At fixed $\vect d$, more passes add computation without adding parameters. At fixed $\vect e$, we can trade distinct blocks for repeats without changing FLOPs. In LC-11.9 (\cref{fig:teaser}), for instance, we keep all six blocks in the first two stages distinct and share weights only in stages~3 and~4. This reduces the parameter count from 28.64M to 11.87M at the same 4.46 GFLOPs per image. 

The spatial filter accounts for less than 2\% of the
weights of a wide ConvNeXt block. Most of the parameter
savings come from reusing the channel-mixing layers.
At Tiny widths, a block in the last stage holds about
$60{\times}$ as many parameters as one in the first stage
for nearly the same FLOPs. We can therefore keep the
early blocks distinct and reuse weights where the blocks
are widest.

\subsection{Model configurations}
\label{sec:configs}
As for naming conventions, we use LC to denote Looped ConvNeXt. The suffixes A, F, P, and N indicate the parameter budgets of ConvNeXt V2-Atto, Femto, Pico, and Nano, respectively.

For our main classification models at these budgets, we keep the Tiny widths and choose $\vect d$ to match each parameter scale. We then choose integer pass counts using the ConvNeXt~V2 depths $(3,3,9,3)$ and $(3,3,27,3)$~\cite{woo2023convnextv2} as starting points (\cref{tab:allconfigs}).

The transition into stage~4 and one block there require $1.18+4.77=5.95$M parameters, already more than the Atto or Femto budget. LC-A and LC-F therefore move the last three block applications to stage~3 and classify the $14{\times}14$ features directly. Both have $\vect e=(3,3,12,0)$, with $d_4=r_4=e_4=0$ for the omitted stage.

At the Pico and Nano budgets, we keep all four stages. In stage~3, LC-P applies one block nine times. LC-N applies a sequence of six blocks five times, giving 30 block applications in place of 27.

At fixed FLOPs, we compare LC-A with LC-F, LC-P with LC-11.9, and LC-F$^+$ with LC-N$^-$. LC-11.9 and LC-U$r$ share the same block configuration $\mathbf d=(3,3,3,1)$ and parameter count (11.87M). LC-11.9 uses $\mathbf r=(1,1,3,3)$ to match the FLOPs of ConvNeXt V2-Tiny, whereas LC-U$r$ uniformly applies every stage $r$ times ($r=1,\ldots,6$) to study scaling at a fixed parameter count.

\vspace{2mm}\noindent\textbf{Reusing pretrained stages.}
For FCMAE fine-tuning, we keep every pretrained block and initialize a new classifier. We repeat either all stages, $\vect r=(2,2,2,2)$, or just the last two, $\vect r=(1,1,2,2)$, preserving the original widths and parameter count.

\section{Experiments}
\label{sec:experiments}

Suppose we have roughly 12M parameters to spend on an image classifier. We could learn six Transformer blocks and apply them repeatedly at a single resolution as bViT~\cite{byra2026bvit}. We could also learn ten ConvNeXt blocks, distribute them across four resolutions, and repeat the blocks within each stage. How do the two compare as we increase the number of passes?

\subsection{Image classification}
\label{sec:setup}

We evaluate top-1 accuracy on all 50,000 ImageNet-1K validation images~\cite{russakovsky2015imagenet} at $224{\times}224$. We report the best validation accuracy using raw weights for supervised models and exponential moving average (EMA) weights for FCMAE fine-tuning. We compute differences in percentage points before rounding. In the tables, G denotes forward GFLOPs per image.

\subsubsection{Looped ConvNets and looped Transformers}
\label{sec:transformers}

In \method{}, we learn $\vect d=(3,3,3,1)$ blocks and apply each stage $r$ times. We call this 11.87M-parameter model LC-U$r$. Our 11.40M-parameter ViT-5~\cite{wang2026vit5} has six blocks of width 384, six heads, $16{\times}16$ patches, and four register tokens. We repeat either all six blocks or just the middle four~\cite{saunshi2025latent}. We also train a six-block, two-pass bViT-style model~\cite{byra2026bvit} with learned absolute positional embeddings and no registers. We use the architecture-specific recipes in \cref{tab:recipes,sec:supprecipes}.

\begin{figure*}[t]
  \centering
  \includegraphics[width=.326\linewidth]{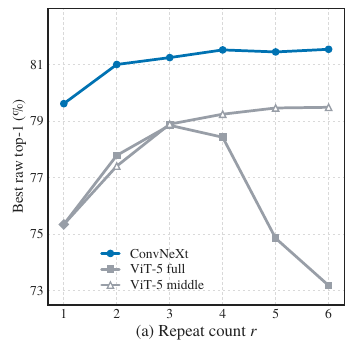}\hfill
  \includegraphics[width=.326\linewidth]{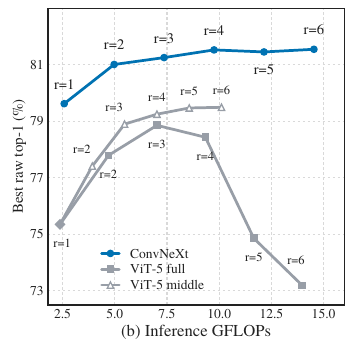}\hfill
  \includegraphics[width=.326\linewidth]{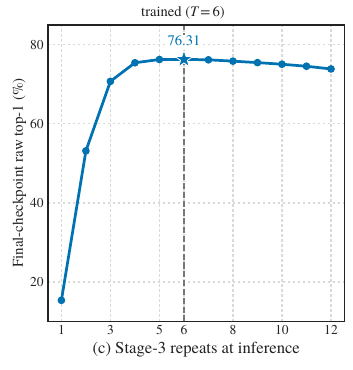}
  \vspace{-10pt}
  \caption{\textbf{Varying the number of passes.} We train separate models for each pass count and plot best raw top-1 accuracy against (a) pass count and (b) inference FLOPs. The two ViT-5 curves share the same single-pass model (gray diamond). (c) We vary the number of passes through stage~3 of a single LC-A checkpoint trained with six. The star marks the highest top-1 accuracy in the sweep.}
  \label{fig:allocation}
  \vspace{-10pt}
\end{figure*}

\begin{table}[t]
  \caption{\textbf{Looped backbones on ImageNet-1K.} We train each model for 300 epochs. In ViT-5, we repeat all six blocks (full) or only the middle four (middle).}
  \label{tab:transformers}
  \centering\small
  \setlength{\tabcolsep}{2.5pt}
  \begin{tabular}{@{}lrrrr@{}}
  \toprule
  Model & $r$ & Params (M) & G & Top-1 (\%)\\
  \midrule
  ViT-5 & 1 & 11.40 & 2.38 & 75.35\\
  \textbf{Looped ConvNeXt} & 1 & 11.87 & 2.58 & \textbf{79.62}\\
  \midrule
  ViT-5, full & 2 & 11.40 & 4.70 & 77.79\\
  ViT-5, middle & 2 & 11.40 & 3.93 & 77.41\\
  bViT-style, full & 2 & 11.40 & 4.60 & 77.44\\
  \textbf{Looped ConvNeXt} & 2 & 11.87 & 4.97 & \textbf{81.01}\\
  \midrule
  ViT-5, full & 3 & 11.40 & 7.02 & 78.86\\
  ViT-5, middle & 3 & 11.40 & 5.47 & 78.90\\
  \textbf{Looped ConvNeXt} & 3 & 11.87 & 7.36 & \textbf{81.26}\\
  \midrule
  ViT-5, full & 4 & 11.40 & 9.34 & 78.44\\
  ViT-5, middle & 4 & 11.40 & 7.02 & 79.25\\
  \textbf{Looped ConvNeXt} & 4 & 11.87 & 9.75 & \textbf{81.53}\\
  \midrule
  ViT-5, full & 5 & 11.40 & 11.66 & 74.86\\
  ViT-5, middle & 5 & 11.40 & 8.57 & 79.47\\
  \textbf{Looped ConvNeXt} & 5 & 11.87 & 12.15 & \textbf{81.46}\\
  \midrule
  ViT-5, full & 6 & 11.40 & 13.98 & 73.19\\
  ViT-5, middle & 6 & 11.40 & 10.11 & 79.50\\
  \textbf{Looped ConvNeXt} & 6 & 11.87 & 14.54 & \textbf{81.55}\\
  \bottomrule
  \end{tabular}
\end{table}

\begin{table}[t!]
  \caption{\textbf{Supervised ImageNet-1K accuracy.} We use published results for ConvNeXt~V2~\cite{woo2023convnextv2} and compute forward FLOPs analytically for \method{}.}
  \label{tab:budgets}
  \centering\small
  \setlength{\tabcolsep}{4pt}
  \begin{tabular}{@{}lrrr@{}}
  \toprule
  Model & Params (M) & G & Top-1 (\%)\\
  \midrule
  ConvNeXt V2-Atto & 3.71 & 0.55 & 76.2\\
  LC-A & 3.56 & 4.40 & \textbf{76.37}\\
  \midrule
  ConvNeXt V2-Femto & 5.23 & 0.78 & 78.0\\
  LC-F & 5.54 & 4.40 & \textbf{79.14}\\
  \midrule
  ConvNeXt V2-Pico & 9.07 & 1.37 & 79.7\\
  LC-P & 9.46 & 4.46 & \textbf{79.89}\\
  \midrule
  ConvNeXt V2-Nano & 15.62 & 2.45 & 81.2\\
  LC-N$^{-}$ & 13.97 & 8.63 & 81.64\\
  LC-N & 15.48 & 9.39 & \textbf{82.17}\\
  \bottomrule
  \end{tabular}
  \vspace{-10pt}
\end{table}

\begin{table*}[t!]
  \caption{\textbf{Learning more distinct blocks at fixed computation.} Within each pair we keep the widths, resolutions, unfolded depths, and 300-epoch training schedule fixed.}
  \label{tab:capacity}
  \vspace{-5pt}
  \centering\small
  \begin{tabular}{@{}lccccrr@{}}
  \toprule
  Model & Unfolded depth $\vect e$ & GFLOPs & Distinct blocks $\vect d$ & Passes $\vect r$ & Params (M) & Top-1 (\%)\\
  \midrule
  LC-A & \multirow{2}{*}{$(3,3,12,0)$} & \multirow{2}{*}{4.40} & $(1,1,2,0)$ & $(3,3,6,0)$ & 3.56 & 76.37\\
  LC-F & & & $(3,3,3,0)$ & $(1,1,4,0)$ & 5.54 & \textbf{79.14}\\
  \midrule
  LC-P & \multirow{2}{*}{$(3,3,9,3)$} & \multirow{2}{*}{4.46} & $(3,3,1,1)$ & $(1,1,9,3)$ & 9.46 & 79.89\\
  LC-11.9 & & & $(3,3,3,1)$ & $(1,1,3,3)$ & 11.87 & \textbf{80.95}\\
  \midrule
  LC-F$^+$ & \multirow{2}{*}{$(3,3,30,0)$} & \multirow{2}{*}{8.63} & $(3,3,3,0)$ & $(1,1,10,0)$ & 5.54 & 79.45\\
  LC-N$^{-}$ & & & $(3,3,10,0)$ & $(1,1,3,0)$ & 13.97 & \textbf{81.64}\\
  \bottomrule
  \end{tabular}
 \vspace{-5pt}
\end{table*}

For ViT-5, it matters a great deal which blocks we repeat. Repeating all six gives 78.86\% accuracy at three passes but only 73.19\% at six, a drop of 5.67 points. Applying the first and last blocks just once avoids this decline. The six-pass ViT-5 then reaches 79.50\%, the best of the Transformers we evaluate (\cref{tab:transformers}).

\method{} outperforms the strongest Transformer at every repeat count we compare, by 2.36 points at three passes and 2.05 at six (\cref{fig:allocation}a). Matching the number of passes does, however, give the two models different amounts of computation. For $r$ passes, \method{} executes $10r$ blocks, compared with $6r$ or $4r+2$ for ViT-5. At comparable inference cost, four passes through \method{} give 81.53\% accuracy at 9.75G, compared with 79.50\% at 10.11G for six passes through the middle four ViT-5 blocks (\cref{fig:allocation}b).

\subsubsection{Looped and feedforward ConvNets}
\label{sec:budgetresults}

How well could we do with a conventional ConvNet of the same size? We compare \method{} with four supervised ConvNeXt~V2 models~\cite{woo2023convnextv2}. Parameter counts differ by less than 6\% in each of the four main pairs (\cref{tab:budgets}).

LC-F and LC-N improve on Femto and Nano by 1.14 and 0.97 points, at $5.6{\times}$ and $3.8{\times}$ the inference cost, respectively. Even LC-N$^{-}$ improves on Nano by 0.44 points with 10.6\% fewer parameters. The gains are more modest for Atto and Pico. Spending $8.0{\times}$ and $3.3{\times}$ as many FLOPs buys us just 0.17 and 0.19 points, respectively.

\subsubsection{How many distinct blocks do we need?}
\label{sec:allocation}

Recall the example in the introduction. We can apply one block nine times or a sequence of three blocks three times. LC-P and LC-11.9 differ only in this choice in stage~3. Both use 4.46G per image, yet learning three blocks raises accuracy from 79.89\% to 80.95\%. In all three comparisons at fixed unfolded depth and FLOPs, the model with more distinct blocks does better, by 1.06--2.77 points (\cref{tab:capacity}).

We can also fix the number of distinct blocks and vary how often we apply them. We train six 11.87M-parameter models, LC-U1 through LC-U6 (\cref{fig:allocation}a). Top-1 accuracy rises from 79.62\% to 81.55\%, a gain of 1.93 points. Four passes already give us almost all of this gain. LC-U4 reaches 81.53\%, just 0.02 points below LC-U6, with 32.9\% fewer FLOPs. We examine its features in \cref{sec:suppfeatures}.

\subsection{Self-supervised learning with DINO}
\label{sec:dino}

Does the advantage over a looped ViT persist when we train without labels?
We train both backbones from scratch with the same DINOv1 recipe~\cite{dino}.
We make six passes through each stage of ConvNeXt~V2-Atto and six passes through the full sequence of eight blocks in ViT-5.
For evaluation, we discard the DINO projection heads and freeze the EMA teachers.
We use labels only for weighted $20$-NN and linear probing. 
For $20$-NN, we assign each validation image a class by a weighted vote of its 20 nearest neighbors in the training set.
For linear probing, we report the best validation accuracy across seven learning rates and 100 probe epochs.

\begin{table}[t]
  \caption{\textbf{Frozen DINO features on ImageNet-1K.}
  Top-1 accuracy (\%) after 300 pretraining epochs.
  The first two rows are from the DINO supplement~\cite[Tab.~4]{dino}.
  Parameter counts and FLOPs exclude the classification and projection heads.}
  \label{tab:dino}
  \vspace{-5pt}
  \centering\footnotesize
  \setlength{\tabcolsep}{3pt}
  \renewcommand{\arraystretch}{1.12}
  \begin{tabular}{@{}lrrrr@{}}
  \toprule
  Backbone & Params (M) & GFLOPs & $20$-NN & Linear\\
  \midrule
  ResNet-50 & 23.51 & 4.09 & 65.6 & 74.5\\
  ViT-S/16 & 21.67 & 4.60 & \textbf{72.8} & \textbf{76.1}\\
  \midrule
  Looped ViT-5 & 3.74 & 5.04 & 66.66 & 66.81\\
  \method{} & \textbf{3.39} & \textbf{3.10} & 67.72 & 70.59\\
  \bottomrule
  \end{tabular}
  \vspace{-5pt}
\end{table}

\begin{figure}[t]
  \centering
  \includegraphics[width=\columnwidth]{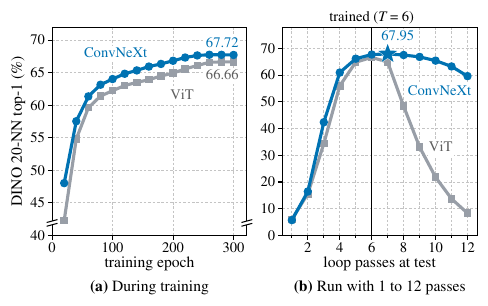}
\vspace{-20pt}
  \caption{\textbf{DINO pretraining and test-time looping.}
  (a) We evaluate both teachers every 20 epochs.
  (b) We fix the weights and vary the number of passes of all possible stages.
  The vertical line marks the training depth.
  Stars mark the best $k$-NN accuracy for \method{} in the sweep.}
  \label{fig:dino_passes}
  \vspace{-10pt}
\end{figure}

\method{} leads the looped ViT by 3.78 points in linear probing (\cref{tab:dino}).
With $20$-NN, \method{} leads the looped ViT at all 15 checkpoints we compare (\cref{fig:dino_passes}a).
The gap is largest early in training, reaching 5.74 points after just 20 epochs.
By epoch~200, \method{} already surpasses the looped ViT's final accuracy (66.83\% vs.\ 66.66\%). After 300 epochs, the gap narrows to 1.05 points, with \method{} using 9\% fewer parameters and 38\% fewer inference FLOPs (\cref{tab:dino}).
It also outperforms the ResNet-50 from DINO by 2.12 points with roughly one-seventh as many parameters.

\begin{figure*}[t!]
  \centering
  \includegraphics[width=\textwidth]{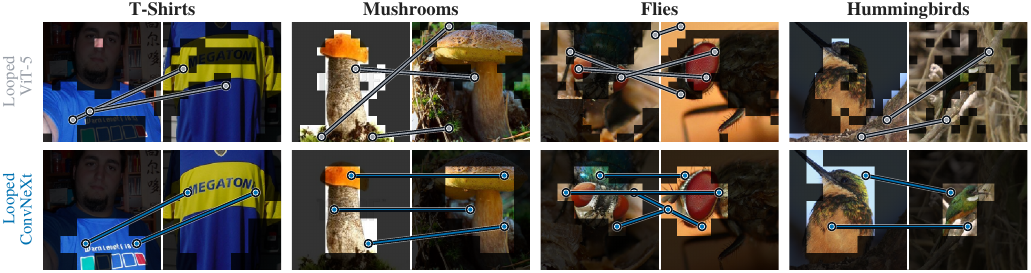}
  \vspace{-15pt}
\caption{\textbf{Patch correspondences across images.}
We match spatial features from the frozen DINO 
after six passes, without any correspondence supervision.
Bright regions indicate patches selected by the first
principal component. Lines connect patches matched by
minimum-cost Euclidean assignment.
After spatial suppression, we retain the same number of
lowest-cost matches for both models in each image pair.
Look closely at the two T-shirts. Although they carry
entirely different words, both matches from \method{}
connect the first and last letters across the two shirts.
Similarly, \method{} matches the caps and stems of the
mushrooms despite their differences in shape and color.}
  \label{fig:dino_correspondence}
   \vspace{-5pt}
\end{figure*}

We train both models for six passes, but only the looped ViT peaks at six (\cref{fig:dino_passes}b).
For \method{}, simply running each stage a seventh time raises $k$-NN accuracy from 67.72\% to 67.95\%.
We examine what happens as we keep iterating in \cref{sec:inference_passes}.

\vspace{2mm}\noindent\textbf{Matching object parts across images.}
For $k$-NN classification, we represent each image by a single vector, averaging over spatial locations in \method{} or taking the class token in ViT-5.
But given two images of hummingbirds, can we use the features at individual locations to match the head of one bird to the head of the other?

For each pair of ImageNet images, we apply the patch-matching procedure of DINOv2~\cite{oquab2024dinov2} separately to the two frozen DINO teachers.
We use the spatial feature maps of \method{} and the patch tokens of ViT-5.
We fit the first principal component (PC1) jointly to both images and use it to select candidate patches.

To decide which patches match, we return to the original high-dimensional features.
We compute the Euclidean distance between every pair of candidates across the two images and find the one-to-one assignment with the smallest total distance.
Since several nearby patches can match the same part of an object, we apply spatial non-maximum suppression before displaying the matches.

Consider the two hummingbirds in \cref{fig:dino_correspondence}.
Both are perched on branches.
The looped ViT matches the branches, while \method{} matches the birds' heads and bodies.
Perhaps more surprisingly, the two T-shirts carry entirely different words, yet both matches from \method{} fall on the lettering. We have so far represented each image by a single vector.
In \cref{sec:correspondence}, we follow individual patches
across passes and ask what they match in another photograph.
Additional examples are in \cref{sec:suppdino}.

\begin{figure*}[t]
  \centering
  \includegraphics[width=\linewidth]{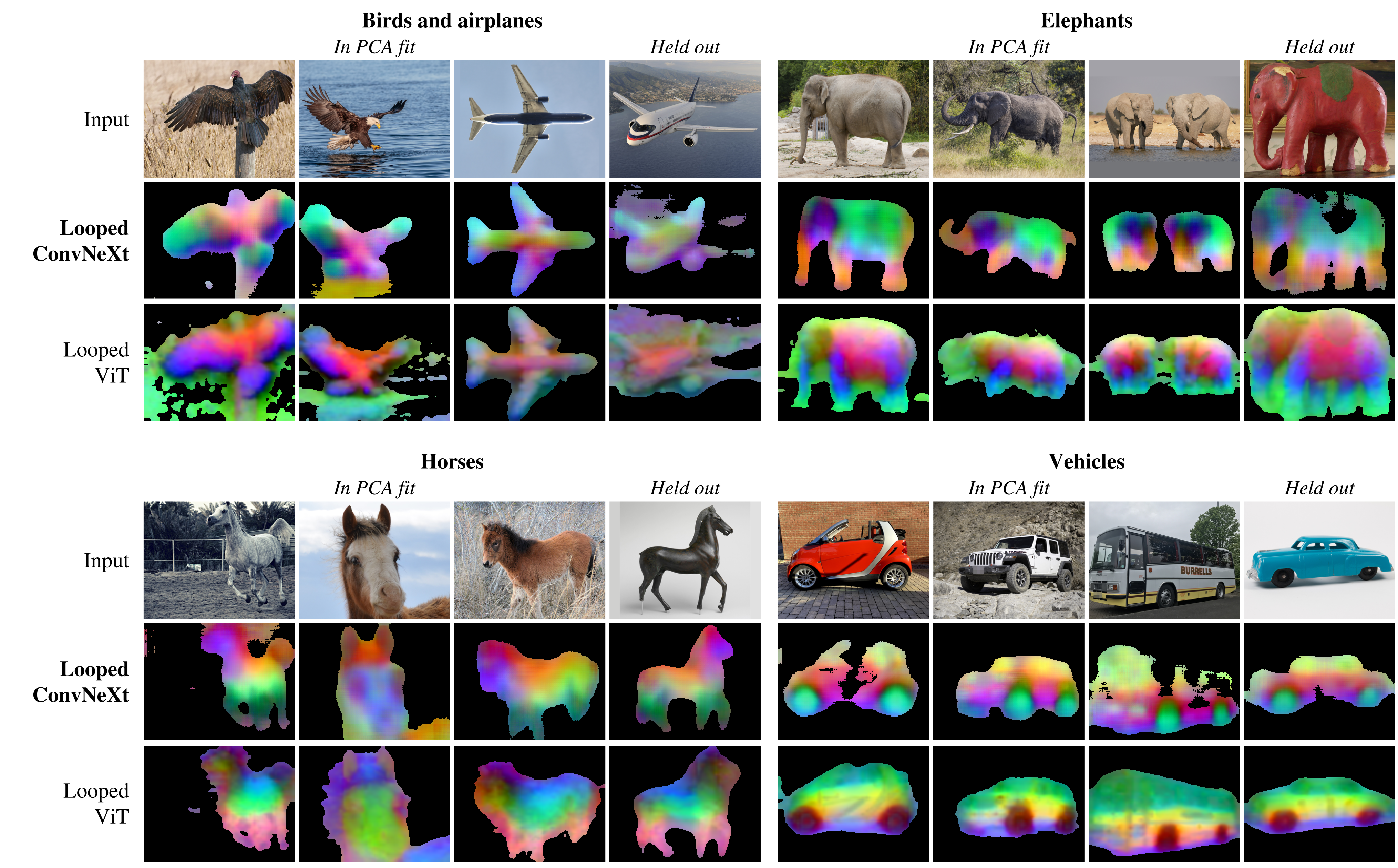}
  \vspace{-15pt}
\caption{\textbf{Visualizing the spatial features learned
by looped ConvNeXt and looped ViT-5 under DINO
self-supervision.}
Following DINOv2~\cite{oquab2024dinov2}, we use the first
principal component to separate the object from the
background and a second PCA to color its parts.
We use two readouts of the same frozen \method{} and the
fifth pass of looped ViT-5.
For each model and image group, we fit both PCAs on six
images and project the remaining two.
We show three images used in the fit and one held-out image.
Notice how the wheels keep their turquoise color across
the red car, the white Jeep, and even the held-out blue
toy car in the ConvNeXt row.
Even where the mask misses much of the bus, its wheels
stand out.
Compare colors only within each row and image group.}
  \label{fig:dino_pca}
  \vspace{-10pt}
\end{figure*}

We also examine how the two backbones organize ImageNet
classes in their feature spaces. Both recover meaningful
semantic neighborhoods, although they differ in which
classes they place together
(\cref{fig:dinoclass}).

\paragraph{Dense features.}
For $k$-NN classification, we average the features of
\method{} over all spatial locations. What can we see before
we average? Following DINOv2~\cite{oquab2024dinov2}, we use
the first principal component to separate the object from
the background and a second PCA to color the patches within
the object (\cref{fig:dino_pca}).

We get cleaner masks if we stop stage~3
after four of its six passes. We then run stage~4 once.
For the colors, we run stage~3 six times and stage~4 three
times. Both maps come from stage~4 of the same frozen
3.4M-parameter ConvNeXt.

Consider the two elephants standing side by side. Their
heads stand out in purple against their green bodies,
but we lose the tusks. We can even pick out the legs of the horse statuette
and the wheels of the toy car. Neither image entered the PCA fits.
The looped ViT trained with the same DINO recipe gives
maps of comparable quality. We describe the readouts and
their limitations in \cref{sec:dense_pca}.
We follow individual patch matches across passes in
\cref{sec:correspondence}.

\begin{table*}[t]
  \centering
  \caption{\textbf{Looped denoisers on ImageNet at $256{\times}256$.}
  At 800K iterations, SiT leads by less than half an FID point
  on a single grid. ConvNeXt leads in both hourglass comparisons.
  Bold marks the lower FID within each pair of backbones at
  the same layout, training length and loop depth. At 400K
  we choose the classifier-free guidance (CFG) scale $w$ for
  each model on FID-10K. All 800K entries in this table use $w=1.75$.
  GFLOPs are per denoiser evaluation, counting one
  multiply--accumulate as one FLOP.}
   \vspace{-5pt}
  \label{tab:generation}
  \label{tab:generation_400k}
  \small
  \resizebox{0.9\linewidth}{!}{%
  \setlength{\tabcolsep}{2.3pt}
  \renewcommand{\arraystretch}{1.035}
  \setlength{\aboverulesep}{1.8pt}
  \setlength{\belowrulesep}{1.8pt}
  \begin{tabular*}{\linewidth}{@{\extracolsep{\fill}}llrrr rrrr rrr@{}}
    \toprule
    & & & & & \multicolumn{2}{c}{FID-50K$\downarrow$} & \multicolumn{2}{c}{IS$\uparrow$} & \multicolumn{3}{c}{Other metrics (no CFG)} \\
    \cmidrule(lr){6-7}\cmidrule(lr){8-9}\cmidrule(l){10-12}
    Layout & Backbone & Params (M) & GFLOPs & $w$ & No CFG & CFG & No CFG & CFG & sFID$\downarrow$ & Prec.$\uparrow$ & Rec.$\uparrow$ \\
    \midrule
    \multicolumn{12}{@{}l@{}}{\GenTableBand{\textbf{33--35M parameters}\enspace $\cdot$\enspace \textbf{400K iterations}\enspace $\cdot$\enspace 3 blocks $\times$ 4 passes}} \\
    \addlinespace[1.5pt]
    \multirow{2}{*}{Isotropic} & SiT & 34.65 & 23.00 & 2.50 & 44.54 & 10.05 & 31.8 & 165.3 & 7.02 & 0.480 & 0.629 \\
     & ConvNeXt & 34.61 & 22.84 & 2.50 & \textbf{43.75} & \textbf{9.76} & 34.2 & 186.8 & 7.66 & 0.518 & 0.593 \\
    \GenPairRule
    Hourglass & ConvNeXt & 32.99 & 5.57 & 2.50 & 41.56 & 8.23 & 37.3 & 209.3 & 9.65 & 0.512 & 0.584 \\
    \midrule
    \multicolumn{12}{@{}l@{}}{\GenTableBand{\textbf{$\sim$104M parameters}\enspace $\cdot$\enspace \textbf{400K iterations}\enspace $\cdot$\enspace 3 blocks $\times$ 4 passes}} \\
    \addlinespace[1.5pt]
    \multirow{2}{*}{Isotropic} & SiT & 104.77 & 68.85 & 2.25 & \textbf{26.94} & 7.48 & 52.2 & 235.0 & 5.54 & 0.583 & 0.627 \\
     & ConvNeXt & 104.12 & 69.74 & 2.00 & 27.29 & \textbf{6.72} & 53.8 & 217.8 & 6.11 & 0.607 & 0.609 \\
    \GenPairRule
    \multirow{2}{*}{Hourglass} & SiT & 100.10 & 19.53 & 2.00 & 32.04 & 6.39 & 47.5 & 199.2 & 6.85 & 0.547 & 0.632 \\
     & ConvNeXt & 103.53 & 18.28 & 2.00 & \textbf{23.52} & \textbf{5.28} & 64.8 & 275.1 & 7.27 & 0.605 & 0.630 \\
    \midrule
    \multicolumn{12}{@{}l@{}}{\GenTableBand{\textbf{$\sim$104M parameters}\enspace $\cdot$\enspace \textbf{800K iterations}\enspace $\cdot$\enspace 3 blocks $\times$ 4 passes}} \\
    \addlinespace[1.5pt]
    \multirow{2}{*}{Isotropic} & SiT & 104.77 & 68.85 & 1.75 & \textbf{21.86} & \textbf{5.11} & 63.6 & 212.7 & 5.70 & 0.611 & 0.641 \\
     & ConvNeXt & 104.12 & 69.74 & 1.75 & 22.34 & 5.19 & 64.2 & 220.4 & 6.02 & 0.631 & 0.621 \\
    \GenPairRule
    \multirow{2}{*}{Hourglass} & SiT & 100.10 & 19.53 & 1.75 & 24.85 & 4.91 & 60.9 & 215.3 & 6.64 & 0.579 & 0.649 \\
     & ConvNeXt & 103.53 & 18.28 & 1.75 & \textbf{18.93} & \textbf{3.80} & 77.7 & 273.8 & 7.17 & 0.629 & 0.643 \\
    \midrule
    \multicolumn{12}{@{}l@{}}{\GenTableBand{\textbf{$\sim$104M parameters}\enspace $\cdot$\enspace \textbf{800K iterations}\enspace $\cdot$\enspace 6 blocks $\times$ 4 passes}} \\
    \addlinespace[1.5pt]
    \multirow{2}{*}{Isotropic} & SiT & 103.63 & 71.11 & 1.75 & \textbf{18.49} & \textbf{4.52} & 72.1 & 235.6 & 5.35 & 0.632 & 0.638 \\
     & ConvNeXt & 102.74 & 72.21 & 1.75 & 18.65 & 4.71 & 71.6 & 240.5 & 5.65 & 0.654 & 0.622 \\
    \GenPairRule
    \multirow{2}{*}{Hourglass} & SiT & 103.71 & 19.79 & 1.75 & 24.97 & 4.67 & 61.2 & 219.0 & 6.99 & 0.575 & 0.641 \\
     & ConvNeXt & 105.76 & 18.26 & 1.75 & \textbf{18.68} & \textbf{3.82} & 79.0 & 273.5 & 7.35 & 0.624 & 0.638 \\
    \bottomrule
  \end{tabular*}}
  \vspace{-5pt}
\end{table*}
\subsection{Class-conditional image generation}
\label{sec:generation}

How much does the choice of backbone matter once we fix
the spatial layout? For image generation, we can make this
comparison twice. We first run both denoisers on a single
grid. We then give them the same hourglass layout.

We train class-conditional flow-matching models~\cite{lipman2023flowmatching}
on ImageNet at $256{\times}256$. In each denoiser, we apply
a sequence of $d$ distinct blocks $r$ times and condition
the normalization layers on the timestep, class label, and
pass. We report one run per model, using the same seed, data
order, and recipe within each pair (AdamW, batch size 256,
learning rate $10^{-4}$, no weight decay, EMA decay 0.9999).

For each setting in \cref{tab:generation}, we draw 50,000
samples with the EMA weights and the 250-step SDE sampler
of SiT~\cite{sit}. We use the ADM code~\cite{adm} to compute
FID~\cite{heusel2017ttur}, sFID, Inception Score (IS)~\cite{salimans2016improved},
and precision and recall~\cite{precrecall}.

\paragraph{Convolution and attention on the same grid.}
Dividing the SD-VAE latents~\cite{ldm} into $2{\times}2$
patches gives both denoisers a $16{\times}16$ grid.
Looped ConvNeXt repeats a sequence of ConvNeXt~V2 blocks at
this resolution, without attention or positional embeddings.
Looped SiT does the same with Transformer blocks.

At roughly 104M parameters, the number of distinct blocks
matters more for FID than the choice between convolution and
attention. At 800K iterations, replacing three wide blocks
with six narrower ones lowers unguided FID from 22.34 to
18.65 for ConvNeXt and from 21.86 to 18.49 for SiT, with
little change in FLOPs.

\begin{figure*}[t]
  \centering
  \includegraphics[width=\linewidth]{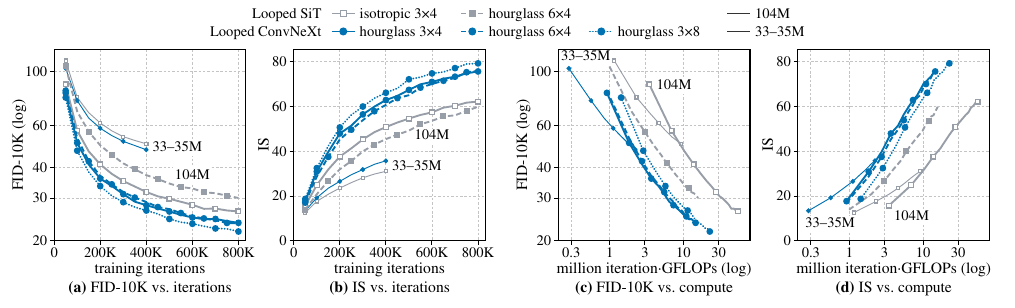}
  \vspace{-20pt}
  \caption{\textbf{More passes or more training iterations?}
 At 800K iterations, the eight-pass hourglass ConvNeXt has lower FID-10K and higher Inception Score than its four-pass counterpart (21.9 vs. 23.7; 79.3 vs. 75.7; a, b). At equal training compute the order reverses: the four-pass model is ahead at every point we can compare, by a margin that shrinks as training proceeds (c, d). We estimate relative training compute as iterations × GFLOPs per denoiser evaluation. Each point uses 10,000 unguided samples, EMA weights, and a 50-step Euler ODE sampler; one run per model.}
  \label{fig:gen_curves}
\end{figure*}

\begin{figure*}[t!]
  \centering
  \includegraphics[width=\linewidth]{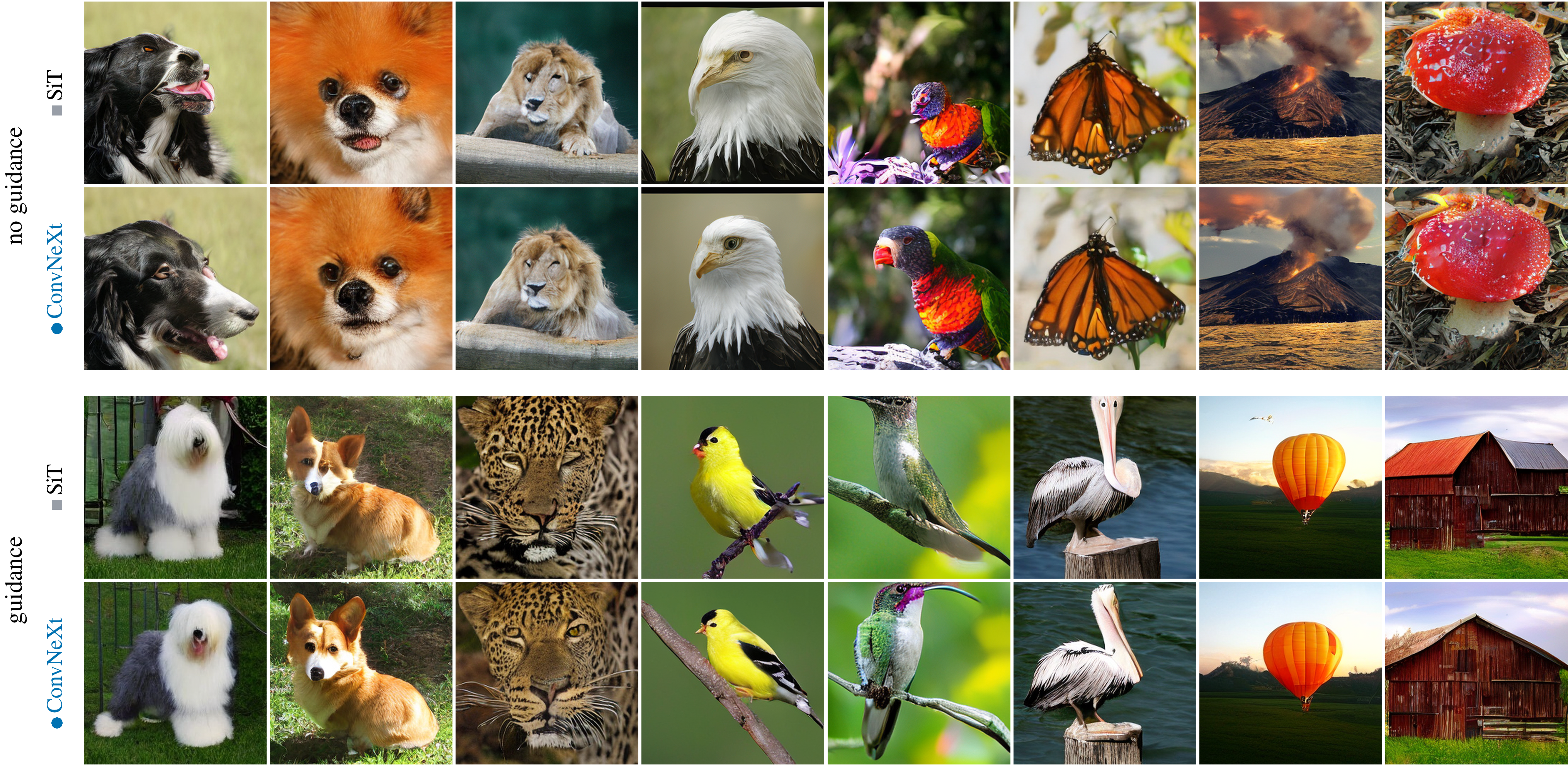}
  \caption{\textbf{What do looped ConvNeXt and looped SiT generate from the same noise?}
  For each vertical pair, we give both hourglass models the
  same class label, initial noise, and noise at each sampling
  step. We sample without guidance in the top two rows and with
  classifier-free guidance at $w=3$ in the bottom two.
  In column seven, both models place the orange balloon
  against a bright sky above dark hills. Now look at the
  yellow birds in column four. Both face left, yet the
  branches they perch on slope in opposite directions.}
  \label{fig:gen_pairs}
  \vspace{-10pt}
\end{figure*}

\paragraph{What happens when both models use a hierarchy?}
Following earlier work on convolutional denoisers~\cite{ai2025dico},
we use distinct blocks at $32{\times}32$ and $16{\times}16$
on the way down and back up. We loop only at $8{\times}8$.
In both models, the output of one pass becomes the input
to the next. In the hourglass ConvNeXt, each block also
passes its own state to the same block on the next pass.
We keep this state only within a denoiser evaluation.
The initial three-block hourglass SiT run diverged. We
restarted it with query--key normalization.

Moving the loop to the coarser grid cuts the cost of both
three-block denoisers by roughly three quarters. What happens
to sample quality? At 800K iterations, unguided FID falls
from 22.34 to 18.93 for ConvNeXt and rises from 21.86 to
24.85 for SiT. With six blocks, ConvNeXt's FID barely
changes (18.65 to 18.68), while SiT's rises from 18.49
to 24.97. At both loop depths, ConvNeXt achieves lower FID
in the hourglass layout.

\paragraph{How much does guidance matter?}
At a classifier-free guidance scale~\cite{cfg} of $w=2$,
the two three-block hourglass models are nearly tied after
800K iterations (5.13 vs.\ 5.17 FID). With the same
checkpoints, lowering $w$ to 1.75 brings FID down to
3.80 for ConvNeXt and 4.91 for SiT. SiT improves slightly
further to 4.89 at $w=1.875$.

Across all seven pairs of backbones in
\cref{tab:generation}, the unguided samples show a consistent
trade-off. ConvNeXt has higher precision, while SiT has
higher recall and lower sFID.

\paragraph{Training a deeper loop.}
Should we run the same blocks more often or train the
model longer? Consider the solid and dashed blue curves
for the 104M hourglass ConvNeXt in
\cref{fig:gen_curves}. Eight passes for 500K iterations
cost about as much as four passes for 800K. At these
checkpoints, the four-pass model has both lower FID-10K
and higher Inception Score.

What if we train both models for 800K iterations?
With the same 250-step sampler used in \cref{tab:generation},
doubling the number of passes lowers unguided FID-50K from
18.93 to 16.90. With guidance, the difference is small
(3.80 vs.\ 3.75). Each denoiser evaluation costs 55.7\%
more in either case (\cref{tab:gen_passes}).

\paragraph{How similar are the samples?}
Consider the two volcanoes in \cref{fig:gen_pairs}.
The class label says nothing about the shape of the mountain,
which way the smoke should drift, or the strip of sunlit
ground in front of it. Yet the two models agree on all
three. Similarities of this kind have also been observed in
independently trained diffusion models~\cite{zhang2024reproducibility,kadkhodaie2024generalization}.

\subsection{Can we introduce loops at fine-tuning?}
\label{sec:pretrained_loops}
\label{sec:fcmae}

So far, we have trained our looped networks from scratch.
Suppose we already have a ConvNet pretrained without ever
repeating a block. We take public FCMAE-pretrained
ConvNeXt~V2 encoders~\cite{woo2023convnextv2} and run selected
stages twice with the same weights.
Following the original schedules, we fine-tune the encoder
and a new head for 600 epochs on Atto and Nano and 300 on
Tiny. Repeating a stage adds no parameters.

\begin{figure*}[ht!]
  \centering
  \includegraphics[width=\linewidth]{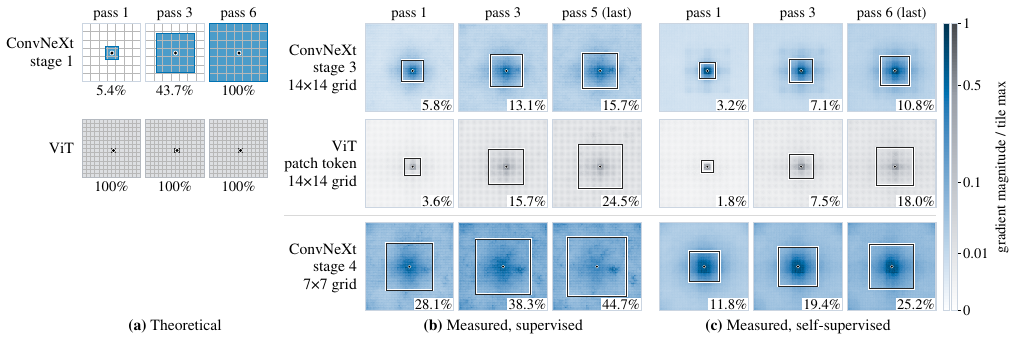}
  \vspace{-20pt}
  \caption{\textbf{Local filters can have global reach.}
  (a) Fraction of the grid that can influence the center
  through the stage~1 convolutions alone or through ViT
  attention in the DINO models.
  (b, c) The outlined square contains half the total
  input-gradient magnitude of a central feature. Percentages
  give its area relative to the image. We use 100 images and
  one model per family in each setting. Model sizes differ.
  For display, we normalize each map by its maximum and raise
  it to the power 0.35.}
  \label{fig:receptive_fields}
  \vspace{-10pt}
\end{figure*}

\begin{table}[t!]
  \caption{\textbf{Looping FCMAE-pretrained encoders.} Best EMA top-1 accuracy (\%) and change in points from the published reference~\cite{woo2023convnextv2} at the same parameter count.}
  \vspace{-5pt}
  \label{tab:fcmae}
  \centering\small
  \setlength{\tabcolsep}{2pt}
  \begin{tabular}{@{}lcrrrrr@{}}
  \toprule
  Scale & $\vect r$ & Params (M) & G & Ref. & Ours & $\Delta$\\
  \midrule
  Atto & $(2,2,2,2)$ & 3.71 & 1.06 & 76.7 & 77.34 & +0.64\\
  Nano & $(2,2,2,2)$ & 15.62 & 4.76 & 81.9 & 81.89 & -0.01\\
  Nano & $(1,1,2,2)$ & 15.62 & 4.08 & 81.9 & 82.12 & +0.22\\
  Tiny & $(2,2,2,2)$ & 28.64 & 8.72 & 83.0 & 83.31 & +0.31\\
  \bottomrule
  \end{tabular}
  \vspace{-10pt}
\end{table}

Repeating every stage puts Atto and Tiny 0.64 and 0.31
points above their published scores. For Nano, accuracy
barely changes (81.89\% vs.\ 81.9\%). Recall that most
of the parameters are in the last two stages. What if we
repeat just these two? Nano reaches 82.12\%, 0.23 points
above our four-stage repeat schedule, and uses 14.3\%
fewer FLOPs per image (\cref{tab:fcmae}).
This also saves an estimated 1.57 EFLOPs during fine-tuning
(\cref{sec:suppcompute}).

\section{What Changes When We Loop a ConvNet?}
\label{sec:loop_analysis}

We can account for the savings in parameters by looking at
where we loop (\cref{sec:design}). What does a ConvNet gain
from applying the same filters repeatedly?

\subsection{How far can a local filter reach?}
\label{sec:receptive_fields}

In a ViT, patches at opposite corners of an image can attend
to each other in a single step. A $7{\times}7$ convolution
can only look three cells away along either axis.
Consider the first stage of our DINO-trained ConvNeXt
(\cref{fig:receptive_fields}a). One pass through its two
blocks gives the center cell a $13{\times}13$ receptive
field through the convolutions alone. Three passes extend
this to $37{\times}37$, and by the sixth pass the entire
$56{\times}56$ grid is within reach. A feedforward stack
of the same depth would cover just as much ground.
With looping, we need only learn two blocks to do so.

How much do distant pixels actually influence a feature?
Both stage~3 of ConvNeXt and the ViT operate on a
$14{\times}14$ grid and already have global reach on the
first pass. Yet in the supervised ViT, a square covering
just 3.6\% of the image accounts for half the input-gradient
magnitude of a central token, compared with 5.8\% in
ConvNeXt. This square grows in both models. By the last
pass, the ViT falls between stages~3 and~4 of ConvNeXt
in both settings (\cref{fig:receptive_fields}b,c).
With DINO, for instance, the square covers 10.8\% of the
image in stage~3, 18.0\% in the ViT, and 25.2\% in
stage~4, one downsampling step later. Even in the ViT,
where attention is global from the first pass, distant
pixels account for a growing share of the gradient.
We see a similar widening inside the loops of both
hourglass denoisers (\cref{fig:gen_field}a).

Does this wider reach make ConvNets rely more on shape?
On the cue-conflict images of Geirhos et al.~\cite{geirhos2019imagenet},
32\% of predictions that agree with either cue follow shape
for the single-pass ConvNeXt, compared with 28--31\% for
models trained with two to five passes (\cref{sec:cue_conflict}).
ImageNet accuracy improves without a corresponding increase
in shape bias.

\subsection{When do the matches shift to the subject?}
\label{sec:correspondence}

Given two photographs of hummingbirds, can we match the
head of one bird to the head of the other? Following the
spatial analysis of DINOv2~\cite{oquab2024dinov2}, we use
the first principal component to select candidate patches
and match their original features by minimum-cost Euclidean
assignment (\cref{sec:suppdino}).

We keep the DINO weights fixed and vary the number of passes
through each ConvNeXt stage or through the full sequence of
ViT blocks. Consider the hummingbirds in
\cref{fig:dino_evolution}. After one pass, both matches
from \method{} fall on the branches. By the third pass,
the selected region in the second photograph has narrowed
around the hummingbird. By the sixth, \method{} matches the
birds' heads and bodies, while the looped ViT still matches
the branches.

What survives two more passes? On the images selected for
correspondence analysis, the mean intersection over union
(IoU) of the six- and eight-pass partitions is 89.0\% for
\method{} and 81.1\% for the looped ViT. Individual matches
can still change. At six passes, both matches from
\method{} connect lettering across the two T-shirts,
even though the shirts carry entirely different words.
At eight passes, only one still does.

There are several ways for patches to exchange information.
In RATS!~\cite{yang2026rats}, patches communicate through
registers that specialize in different object parts.
Here, patches on the same part can acquire similar features
even in a ConvNet with no attention (\cref{fig:dino_pca}).

\subsection{Changing the number of passes at test time}
\label{sec:inference_passes}

\begin{figure*}[t]
  \centering
  \includegraphics[width=0.95\linewidth]{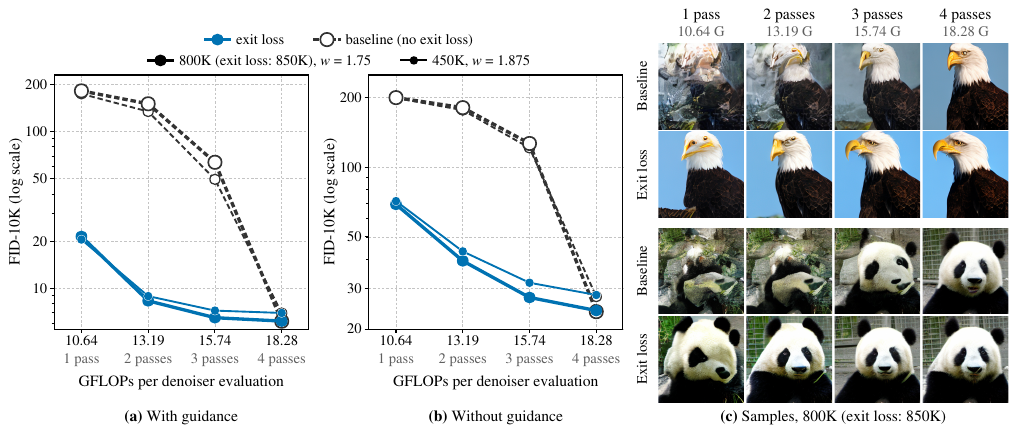}
  \vspace{-10pt}
  \caption{\textbf{An extra loss lets the denoiser stop a pass early.}
  (a, b) We run one to four middle passes at each of 50 ODE steps and
  measure FID on 10,000 samples. The thin curves compare two 450K runs.
  The thick curves compare the 800K baseline with the same checkpoint
  fine-tuned for 50K more iterations with the exit loss.
  (c) Look at the panda after two passes. With the exit loss, both ears
  and the dark patches around the eyes are already visible.}
  \label{fig:exit_loss}
  \vspace{-10pt}
\end{figure*}

Does this stability extend to image classification?
When we run the six-pass DINO models for eight passes,
\method{} retains nearly the same $k$-NN accuracy, while the
looped ViT loses 18.3 points on its class token
(\cref{fig:dino_passes}b).

\paragraph{Where we change the pass count matters.}
We trained LC-U4 with four passes through each stage.
Two extra passes in stage~1 or stage~3 add six block
executions in either case. The drop in top-1 accuracy is
0.49 points in stage~1 and 0.29 in stage~3. Extending all
four stages together costs 1.88 points, considerably more
than extending any one stage alone (\cref{fig:stage}a).

Can we save computation by stopping early?
LC-A was trained with six passes through stage~3. With the
final checkpoint and the same classifier, stopping after five
reduces the cost from 4.40 to 3.93 GFLOPs per image.
We save 10.7\% of the FLOPs for a drop of just 0.04 points
in top-1 accuracy (\cref{fig:allocation}c).

\paragraph{Can we stop a denoiser early?}
\label{sec:elastic}
At 450K iterations, stopping the hourglass ConvNeXt
after three of its four passes raises guided FID-10K from
6.97 to 49.68. We only ever asked the model to predict
the velocity after the fourth pass.

What if we also ask it to predict the velocity earlier?
From the same 400K checkpoint, we repeat the last 50K
iterations with an additional flow-matching loss at a
randomly chosen earlier pass~\cite{goyal2026elt}. Now stopping one pass early
raises guided FID-10K from 6.98 to just 7.22
(\cref{fig:exit_loss}a). After two passes at $t=0.5$, the effective receptive field
of the prediction covers 84\% of its four-pass area with the
exit loss and 37\% without it (\cref{fig:gen_field}c).

We also fine-tune the 800K checkpoint for 50K iterations
with the exit loss. At 850K, stopping one pass early saves
13.9\% of the FLOPs per denoiser evaluation and raises
guided FID-10K from 6.19 to 6.51 (\cref{tab:elastic_hourglass}).

\section{Discussion}
\label{sec:discussion}

What makes a convolution worth repeating?
On its second pass, a filter sees the same neighbors.
What changes is how much of the image each neighbor
has seen. In the later stages of ConvNeXt, these
neighbors are farther apart in the input image, and
the blocks have more weights to reuse.

Why does ConvNeXt stay ahead even though the ViT
gains more from looping?
One possibility is that looping allows ConvNeXt to
exploit the local cues it already models well over
increasingly large regions of the image.
Consider a cat with the texture of an elephant.
Seeing more of the image gives the classifier a
better view of the cat's outline. It also gives it
more elephant skin.
A wider receptive field need not imply a stronger
preference for shape (\cref{fig:cue_conflict}).

Curiously, we could afford to give each pass its own
spatial filters. Most of the weights in a ConvNeXt
block mix channels at a single location. In LC-11.9
(\cref{tab:capacity}), sharing the channel-mixing
layers and learning a different spatial filter on
each pass would add just 0.19M parameters at
identical FLOPs. Should we use the same spatial
filter once its neighbors have seen considerably
more of the image?

How much work should we leave to the last pass?
An intermediate representation can be useful to
the next pass and still make a poor prediction on
its own. In our denoiser, the third pass only has
to give the fourth pass what it needs to predict
the velocity. Asking it to predict the velocity
itself changes how early the network draws on
distant pixels and allows us to stop sooner
(\cref{fig:exit_loss,fig:gen_field}).

So far, we have asked \emph{where} in a network
to spend an extra pass. Generation also lets us
ask \emph{when}. The denoiser draws on a much
larger region at high noise levels than it does
as the image takes shape. Yet we run the same
number of passes at every denoising step.
Could we generate better images at the same cost
by spending more passes early in sampling and
fewer toward the end?

\section*{Acknowledgments}

We thank the members of the 3P Vision Group for
many helpful discussions, David Forsyth for his
feedback on the manuscript, and Krishna Murthy Jatavallabhula for his suggestions on the figures.
We also thank Alan Yuille for insightful discussions on convolutions and Transformers that helped shape our analysis of effective receptive fields.
We are especially grateful to Thomas Serre,
whose inspiring keynote at CVPR~2026 encouraged
us to revisit convolutions from a fresh perspective.

{\small
\bibliographystyle{ieeenat_fullname}
\bibliography{references}
}
\clearpage
\input{supplementary}

\end{document}

%% file: preamble.tex
\usepackage{mathtools}
\usepackage{booktabs}
\usepackage{multirow}
\usepackage{xcolor}\usepackage{array}
\usepackage{microtype}
\definecolor{cvprblue}{rgb}{0.21,0.49,0.74}
\usepackage[pagebackref,breaklinks,colorlinks,allcolors=cvprblue]{hyperref}
\def\confName{CVPR}
\def\confYear{2027}
\newcommand{\method}{Looped ConvNeXt\xspace}

\newcommand{\vect}[1]{\boldsymbol{#1}}

\ifdefined\colorbox
  \newcommand{\GenTableBand}[1]{%
    \begingroup\setlength{\fboxsep}{0pt}%
    \rlap{\colorbox[rgb]{0.945,0.960,0.969}{%
      \makebox[\linewidth][l]{\rule[-.34em]{0pt}{1.27em}%
        \hspace{4pt}\textcolor[rgb]{0.078,0.337,0.475}{#1}}}}%
    \endgroup}
  \newcommand{\GenPairRule}{%
    \noalign{\vskip\aboverulesep{\color[gray]{.70}\hrule height .3pt}\vskip\belowrulesep}}
\else
  \newcommand{\GenTableBand}[1]{\hspace{4pt}#1}
  \newcommand{\GenPairRule}{\midrule[.3pt]}
\fi
\graphicspath{{figures/}}

\AtBeginDocument{\hfuzz=1pt}
\hypersetup{pdfauthor={Anonymous},pdftitle={Looped ConvNeXt: Stage-wise Convolutional Recurrence under Parameter Budgets}}

%% file: supplementary.tex
\appendix

\section{Model configurations}
\label{sec:suppconfigs}
\Cref{tab:allconfigs} lists the supervised models and their repeat schedules. All use the first three or all four Tiny widths $(96,192,384,768)$, ending at $14\times14$ or $7\times7$, respectively. A, F, P, and N refer to the Atto, Femto, Pico, and Nano parameter budgets.

LC-11.9 uses the Tiny unfolded depth with 11.87M parameters. LC-U$r$ keeps the same distinct blocks but runs every stage $r$ times. LC-F$^+$ extends LC-F from four to ten passes in stage three. LC-N$^-$ is a smaller alternative to LC-N with no fourth stage. Both LC-F$^+$ and LC-N$^-$ execute 30 blocks in stage three, allowing us to compare three distinct blocks repeated ten times with ten repeated three times.

\begin{table*}[t]
\caption{\textbf{Supervised ConvNeXt configurations.} For each stage, unfolded depth is $e_s=d_sr_s$. We report the best raw top-1 accuracy (\%) over 300 epochs.}
\label{tab:allconfigs}
\centering\small
\begin{tabular}{@{}lcccccr@{}}
\toprule
Model & $\vect d$ & $\vect r$ & $\vect e$ & Params (M) & GFLOPs & Top-1\\
\midrule
LC-A & $(1,1,2,0)$ & $(3,3,6,0)$ & $(3,3,12,0)$ & 3.56 & 4.40 & 76.37\\
LC-F & $(3,3,3,0)$ & $(1,1,4,0)$ & $(3,3,12,0)$ & 5.54 & 4.40 & 79.26\\
LC-F$^+$ & $(3,3,3,0)$ & $(1,1,10,0)$ & $(3,3,30,0)$ & 5.54 & 8.63 & 79.45\\
LC-P & $(3,3,1,1)$ & $(1,1,9,3)$ & $(3,3,9,3)$ & 9.46 & 4.46 & 79.89\\
LC-11.9 & $(3,3,3,1)$ & $(1,1,3,3)$ & $(3,3,9,3)$ & 11.87 & 4.46 & 80.95\\
LC-U1 & $(3,3,3,1)$ & $(1,1,1,1)$ & $(3,3,3,1)$ & 11.87 & 2.58 & 79.62\\
LC-U2 & $(3,3,3,1)$ & $(2,2,2,2)$ & $(6,6,6,2)$ & 11.87 & 4.97 & 81.01\\
LC-U3 & $(3,3,3,1)$ & $(3,3,3,3)$ & $(9,9,9,3)$ & 11.87 & 7.36 & 81.26\\
LC-U4 & $(3,3,3,1)$ & $(4,4,4,4)$ & $(12,12,12,4)$ & 11.87 & 9.75 & 81.53\\
LC-U5 & $(3,3,3,1)$ & $(5,5,5,5)$ & $(15,15,15,5)$ & 11.87 & 12.15 & 81.46\\
LC-U6 & $(3,3,3,1)$ & $(6,6,6,6)$ & $(18,18,18,6)$ & 11.87 & 14.54 & 81.55\\
LC-N$^{-}$ & $(3,3,10,0)$ & $(1,1,3,0)$ & $(3,3,30,0)$ & 13.97 & 8.63 & 81.64\\
LC-N & $(3,3,6,1)$ & $(1,1,5,3)$ & $(3,3,30,3)$ & 15.48 & 9.39 & 82.17\\
\bottomrule
\end{tabular}
\end{table*}

\vspace{2mm}\noindent\textbf{FCMAE model definitions.}
The pretrained Atto model has widths $(40,80,160,320)$ and independent depths $(2,2,6,2)$. Nano has widths $(80,160,320,640)$ and depths $(2,2,8,2)$. Tiny has widths $(96,192,384,768)$ and depths $(3,3,9,3)$. These widths and distinct depths define the pretrained stage bodies used for FCMAE fine-tuning.

\section{Training and evaluation details}
\label{sec:supprecipes}
\vspace{2mm}\noindent\textbf{Recipe sources and implemented settings.}
\Cref{tab:recipes} reports the settings used in \cref{sec:experiments}. For supervised ConvNeXt V2, we adapt the ConvNeXt training recipe~\cite[Table~5]{liu2022convnext}. Both ViT-5~\cite{wang2026vit5} and our six-block bViT-style control use the same recipe adapted from bViT~\cite{byra2026bvit}. We retain the ViT-5 validation crop ratio for both controls. FCMAE fine-tuning follows the scale-specific ConvNeXt V2 recipes~\cite{woo2023convnextv2,convnextv2code}.

\begin{table*}[t]
\caption{\textbf{Supervised training and FCMAE fine-tuning at $224\times224$.} Peak rates include any batch scaling and precede layer-wise decay. RA denotes RandAugment.}
\label{tab:recipes}
\centering\small
\setlength{\tabcolsep}{4pt}
\begin{tabular}{@{}lccccc@{}}
\toprule
Setting & \shortstack{ConvNeXt\\scratch} & \shortstack{Transformer\\scratch} & \shortstack{Atto\\FCMAE FT} & \shortstack{Nano\\FCMAE FT} & \shortstack{Tiny\\FCMAE FT}\\
\midrule
Initialization & Random & Random & FCMAE & FCMAE & FCMAE\\
Epochs & 300 & 300 & 600 & 600 & 300\\
Global batch & 4096 & 1024 & 1024 & 1024 & 1024\\
Optimizer & \multicolumn{5}{c}{AdamW}\\
Peak learning rate & 0.004 & 0.0005 & 0.0008 & 0.0008 & 0.0032\\
LR schedule & \multicolumn{5}{c}{Cosine}\\
Warmup epochs & 20 & 30 & 0 & 0 & 40\\
Weight decay & 0.05 & 0.05 & 0.3 & 0.3 & 0.05\\
Layer-wise LR decay & None & None & 0.9 & 0.9 & 0.9\\
Maximum DropPath & 0.1 & 0 & 0.1 & 0.1 & 0.2\\
Mixup $\alpha$ & 0.8 & 0.8 & 0 & 0.5 & 0.8\\
CutMix $\alpha$ & 1.0 & 1.0 & 0 & 0.5 & 1.0\\
Label smoothing & 0.1 & 0.1 & 0.2 & 0.2 & 0.1\\
Augmentation & RA & RA & RA & RA & RA\\
Validation crop ratio & 0.875 & 1.0 & 0.875 & 0.875 & 0.875\\
EMA decay & 0.9999 & 0.99995 & 0.9999 & 0.9999 & 0.9999\\
Reported weights & Raw & Raw & EMA & EMA & EMA\\
\bottomrule
\end{tabular}
\end{table*}

\vspace{2mm}\noindent\textbf{Optimization and augmentation.}
We use AdamW~\cite{loshchilov2019adamw} with $(\beta_1,\beta_2)=(0.9,0.999)$ and no gradient clipping. We exclude biases and one-dimensional normalization parameters from weight decay. In ConvNeXt, DropPath probabilities follow the unfolded execution order, so different passes through a shared block occupy distinct positions in the schedule.

Training uses random resized crops, horizontal flips, ImageNet normalization, RandAugment (\texttt{rand-m9-mstd0.5-inc1}), and random erasing with probability 0.25. We use cross-entropy with smoothed labels or soft targets from Mixup~\cite{zhang2018mixup} and CutMix~\cite{yun2019cutmix}. Validation uses bicubic resizing followed by a center crop.

\vspace{2mm}\noindent\textbf{FCMAE initialization.}
We load the pretraining-only \texttt{convnextv2\_\{variant\}.fcmae} weights. Layer-wise decay scales the base learning rate for each encoder parameter group. The new classifier uses the full rate.

\begin{table*}[t]
\caption{\textbf{DINO training recipes for the two looped backbones.} Batch size counts source images before multi-crop augmentation. Schedules use a 300-epoch horizon.}
\label{tab:dinorecipe}
\centering\small
\setlength{\tabcolsep}{5pt}
\begin{tabular}{@{}lcc@{}}
\toprule
Setting & Looped ConvNeXt & Looped ViT-5\\
\midrule
Distinct blocks & $(2,2,6,2)$ & 8\\
Body repeats & $(6,6,6,6)$ & 6, full body\\
Widths & $(40,80,160,320)$ & 192\\
Attention heads / patch size & --- & 3 / $16\times16$\\
Register tokens & 0 & 4\\
Frozen-feature readout & Global average, 320D & Class token, 192D\\
Projection MLP & \multicolumn{2}{c}{3 layers, hidden width 2,048}\\
Bottleneck / output dimensions & \multicolumn{2}{c}{256 / 4,096}\\
\midrule
Schedule horizon (epochs) & \multicolumn{2}{c}{300}\\
Global batch & \multicolumn{2}{c}{1024}\\
Optimizer & \multicolumn{2}{c}{AdamW}\\
Peak learning rate & \multicolumn{2}{c}{0.002}\\
LR warmup / decay & \multicolumn{2}{c}{10 epochs / cosine}\\
Weight decay schedule & \multicolumn{2}{c}{Cosine, $0.04\!\rightarrow\!0.4$}\\
Teacher EMA momentum & \multicolumn{2}{c}{Cosine, $0.996\!\rightarrow\!1$}\\
Student / teacher DropPath & \multicolumn{2}{c}{0.1 / 0}\\
Student temperature & \multicolumn{2}{c}{0.1}\\
Teacher temperature & \multicolumn{2}{c}{$0.04\!\rightarrow\!0.07$, 30 epochs}\\
Center momentum & \multicolumn{2}{c}{0.9}\\
Gradient clipping & \multicolumn{2}{c}{Per-parameter norm 3}\\
Global crops & \multicolumn{2}{c}{$2\times224^2$, scale $(0.4,1)$}\\
Local crops & \multicolumn{2}{c}{$8\times96^2$, scale $(0.05,0.4)$}\\
\bottomrule
\end{tabular}
\end{table*}

\section{DINO training and representation analysis}
\label{sec:suppdino}
\vspace{2mm}\noindent\textbf{Backbones and common training recipe.}
We adapt DINOv1~\cite{dino} to two compact backbones (\cref{tab:dinorecipe}). The DINO backbone uses all four native Atto stages. The supervised LC-A in Appendix~\ref{sec:suppconfigs} uses three Tiny-width stages. For ViT-5, we repeat all eight blocks as a unit. Both students start from random weights and process all ten crops per image. The EMA teachers process only the two global crops.

The projection MLP feeds an L2-normalized bottleneck and a weight-normalized output layer. We freeze the output layer for the first epoch and then learn its weights and scale. AdamW uses $(\beta_1,\beta_2)=(0.9,0.999)$ and excludes biases and one-dimensional parameters from weight decay. The learning rate and teacher temperature warm up linearly. We follow the \href{https://github.com/facebookresearch/dino}{DINOv1 implementation} for color jitter, grayscale conversion, Gaussian blur, solarization, and horizontal flips, with bicubic resizing and ImageNet normalization.

\vspace{2mm}\noindent\textbf{Weighted $k$-NN evaluation.}
We resize the shorter side to 256 pixels using bicubic interpolation and take a $224\times224$ center crop. We extract frozen teacher features before the projection head in FP32 and L2-normalize them. For each of 50,000 validation queries $z$, we find its 20 nearest neighbors by cosine similarity among all 1,281,166 training features $z_i$. Given their training labels $y_i$, the score for class $c$ is
\begin{equation}
 v_c(z)=\sum_{i\in\mathcal N_{20}(z)}
 \exp\!\left(\frac{z^\top z_i}{0.07}\right)\mathbf{1}[y_i=c].
\end{equation}
We predict the class with the largest score. We use the same evaluation protocol at all 15 shared checkpoints, spaced 20 epochs apart.

ConvNeXt leads by 1.05 percentage points at epoch 300 (\cref{fig:dino_passes}a). Its best observed score is 67.75\% at epoch 260, within 0.04 points of the final score. We compare both models at epoch 300 in \cref{tab:dino}.

\begin{figure}[t]
\centering
\includegraphics[width=\linewidth]{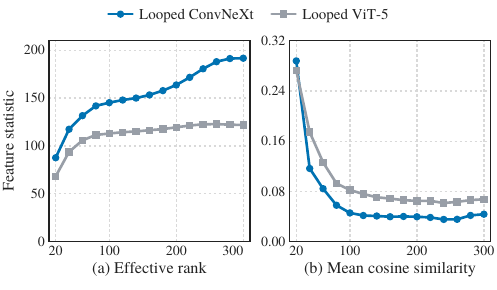}
\caption{\textbf{DINO feature statistics.} Both horizontal axes show pretraining epochs. (a) Effective rank of the covariance of L2-normalized features. (b) Mean cosine similarity between distinct validation images before centering. See \cref{fig:dino_passes}a for weighted $20$-NN accuracy.}
\label{fig:dinodiagnostics}
\end{figure}

\vspace{2mm}\noindent\textbf{Feature covariance and similarity.}
We center the L2-normalized validation features and compute the eigenvalues $\lambda_j$ of their covariance matrix. With $p_j=\lambda_j/\sum_k\lambda_k$, the effective rank of this matrix~\cite{roy2007effectiverank} is
\begin{equation}
 r_{\mathrm{eff}}=\exp\!\left(-\sum_jp_j\log p_j\right).
\end{equation}
From epoch 20 to 300, effective rank rises from 87.66 to 191.62 for ConvNeXt and from 68.17 to 121.86 for ViT-5 (\cref{fig:dinodiagnostics}a). In both models, variance spreads across more directions. The feature dimensions differ (320 and 192), so we interpret these changes within each backbone.

For the uncentered, L2-normalized image features $z_a$ from the $N_{\mathrm{val}}=50{,}000$ validation images, mean pairwise cosine similarity is
\begin{equation}
 S=\frac{1}{N_{\mathrm{val}}(N_{\mathrm{val}}-1)}
 \sum_{a\ne b}z_a^\top z_b.
\label{eq:suppimagecosine}
\end{equation}
ConvNeXt's mean similarity falls from 0.2878 at epoch 20 to 0.0356 at epoch 260, then rises to 0.0437 at epoch 300 while accuracy changes little. ConvNeXt has lower similarity than ViT-5 at every shared checkpoint from epoch 40 onward (\cref{fig:dinodiagnostics}b). This statistic compares images. In \cref{sec:suppfeatures}, we compare spatial maps across channels within each image.

\begin{figure*}[t]
\centering
\includegraphics[width=\linewidth]{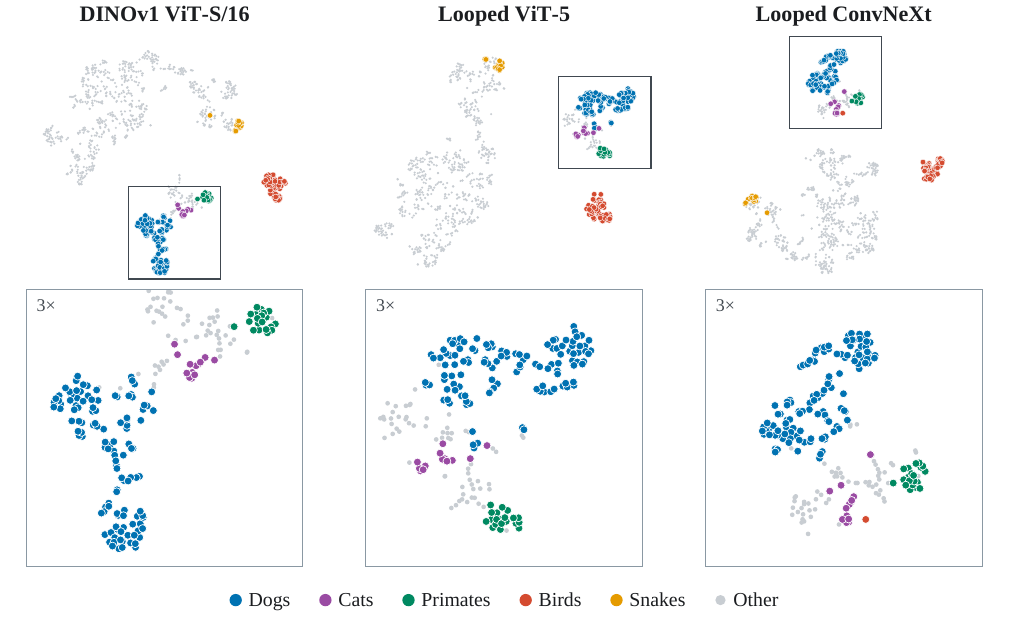}
\vspace{-20pt}
\caption{\textbf{Which classes are neighbors?}
We visualize the class representations learned under
DINO self-supervision.
The enlarged regions highlight the neighborhoods of
dogs, cats, and primates.
Notice how several dog and cat classes intermingle in
the looped ViT, whereas the two groups are more clearly
separated in the looped ConvNeXt.
Interestingly, one bird class in the latter finds
itself surrounded by cats. Note: each point represents one ImageNet class. We fit t-SNE separately for each backbone and highlight the same five groups in all three panels. } 
\label{fig:dinoclass}
\end{figure*}

\paragraph{Which classes stay together?}
Following DINOv1~\cite[Appendix H]{dino}, we average the final global features of the 50 validation images in each ImageNet class. We reduce the 1,000 class means to 30 dimensions by PCA and run t-SNE with perplexity 20 for 5,000 iterations (\cref{fig:dinoclass}). We compare the two 300-epoch looped teachers with the released 800-epoch DINOv1 ViT-S/16. Both looped models recover the same distinct clusters as the 800-epoch ViT-S/16 baseline.

\begin{figure*}[t]
  \centering
  \includegraphics[width=\linewidth]{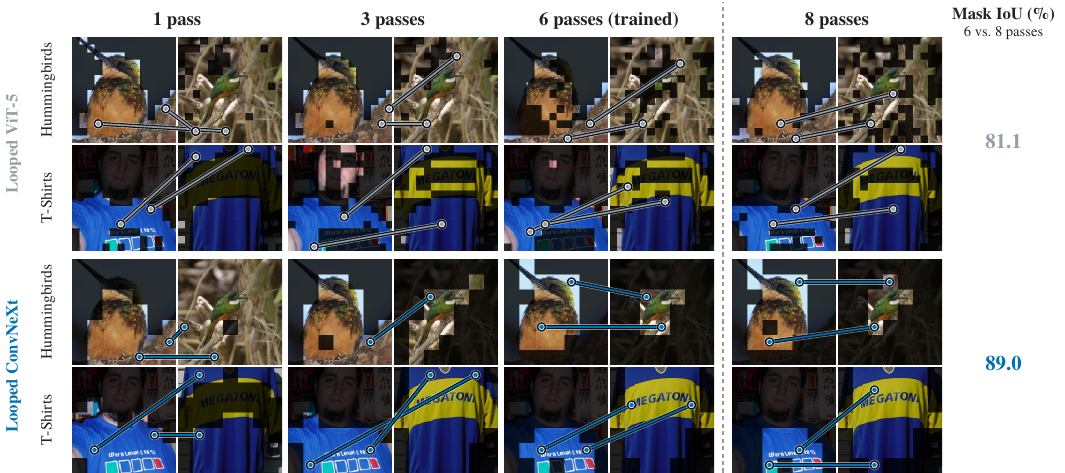}
  \caption{\textbf{From branches to birds.}
  We train both DINO models for six passes.
  Bright regions mark the patches selected at each depth.
  Lines show the two lowest-cost matches retained after
  spatial suppression. The last column measures how
  much the regions selected at six and eight passes overlap
  for each image pair (IoU, in percent).}
  \label{fig:dino_evolution}
\end{figure*}

\paragraph{What matches across images?}
We follow the patch correspondence analysis of DINOv2~\cite{oquab2024dinov2} using the final spatial features of our six-pass DINO teachers. For each pair and backbone, we fit PCA jointly to the two feature maps. For each example shown, we visually select the sign that best captures the foreground across both images. We match the retained features by minimum-cost one-to-one assignment using Euclidean distance and suppress matches within two grid cells of an accepted match at either endpoint.

\Cref{fig:dino_correspondence} shows four selected pairs.
On the mushrooms, \method{} matches the caps and follows the
stems, while two ViT matches fall on the surrounding vegetation.
On the flies, several matches from \method{} lie on the heads.
We follow the hummingbirds and T-shirts across passes in
\cref{fig:dino_evolution}.

\paragraph{Comparing passes.}
For \cref{fig:dino_evolution}, we repeat the full forward pass at each depth and fit PC1 anew to the final spatial features of each pair. We orient the six-pass axis toward the foreground as above. At each other depth, we choose the sign that gives a nonnegative dot product with that axis in the same backbone. We then select patches with positive scores and recompute the assignment. The grids are $14\times14$ for ViT-5 and $7\times7$ for ConvNeXt.

For mask IoU, we compare six and eight passes on the ImageNet
validation examples selected for correspondence analysis. After aligning the PC1 axes as above, we compute IoU separately for positive and negative scores, pooling intersection and union counts over both images in each pair. We average the two IoUs within each pair and then average over pairs. This gives equal weight to both sides of the partition without requiring a manual choice of foreground.

\subsection{Which passes give the clearest maps?}
\label{sec:dense_pca}

\begin{figure*}[tp]
  \centering
  \includegraphics[width=\linewidth]{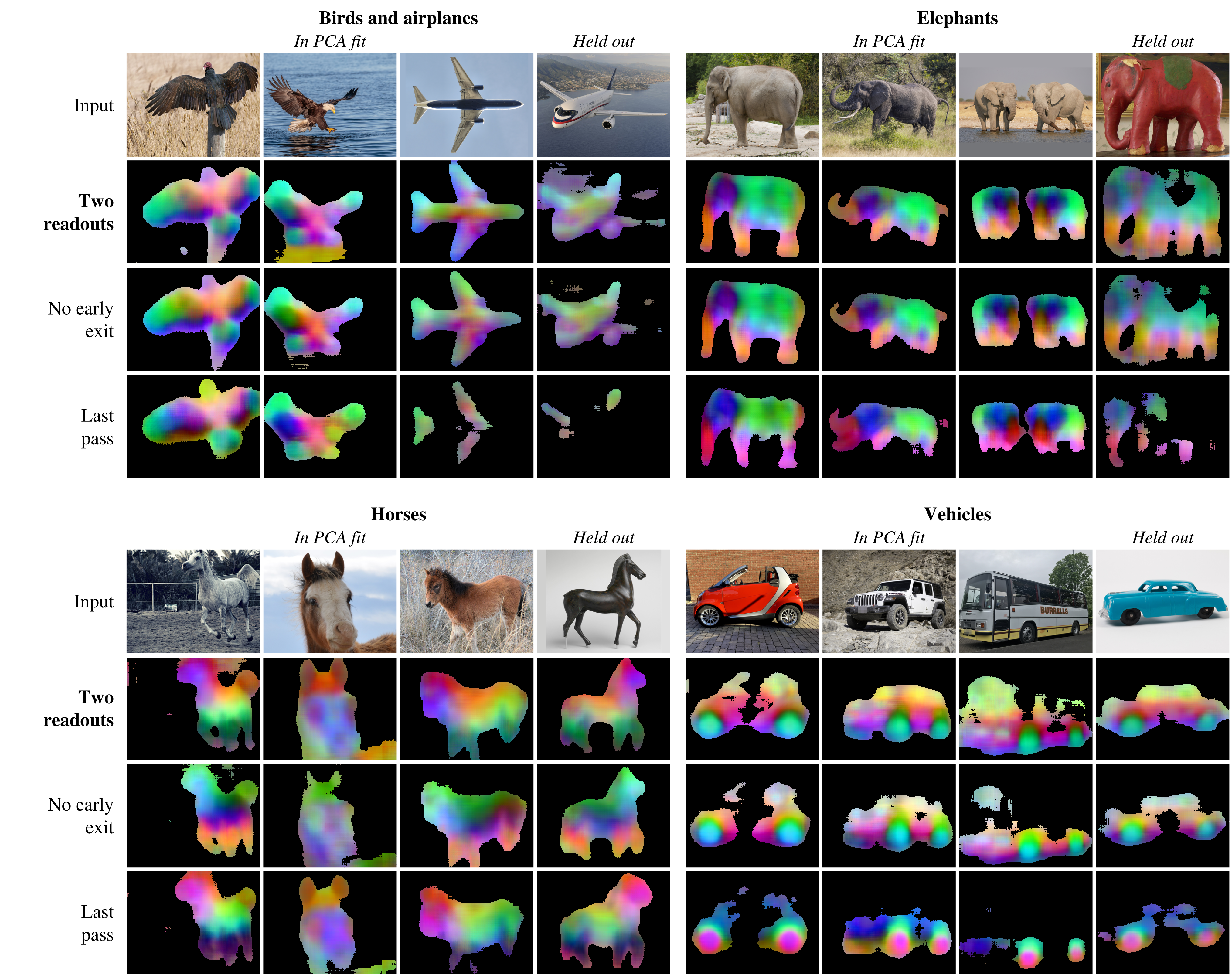}
  \caption{\textbf{The last pass can leave out much of the object.}
  Look at the airplane photographed from below.
  At the last pass, the mask picks out parts of the wings
  and tail but misses the fuselage. For the bus, the mask
  retains little beyond the wheels. The horse statuette is recognizable in
  all three rows. We vary where we read the features of
  the same frozen \method{}.}
  \label{fig:dino_pca_passes}
\end{figure*}

\begin{figure*}[tp]
  \centering
  \includegraphics[width=\linewidth]{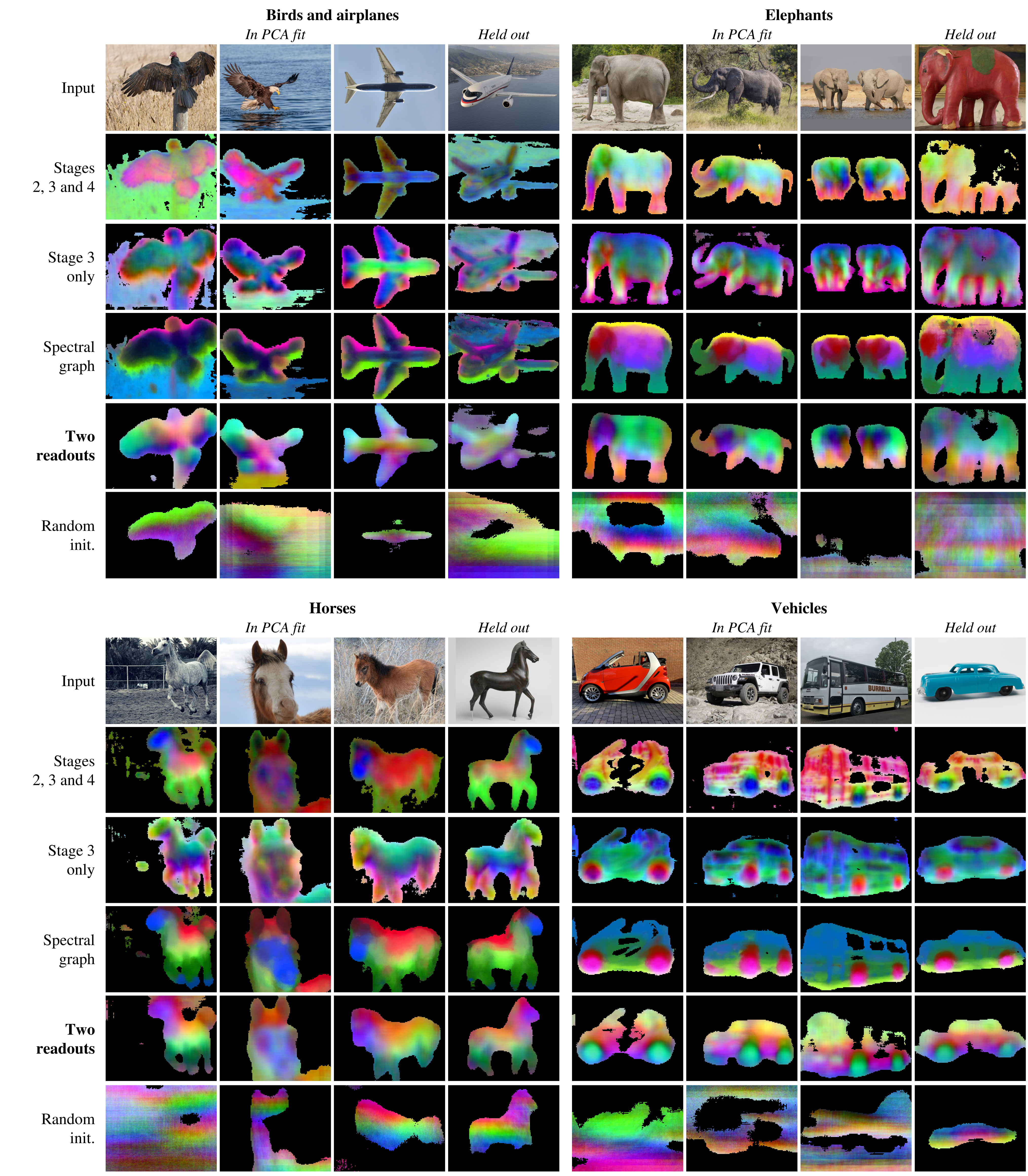}
  \caption{\textbf{How much can we tell from a silhouette?}
  Even at random initialization, the ConvNet outlines the
  horse statuette and much of the toy car. Now look at the
  wheels of the toy car. Two distinct regions stand out in
  the trained model. The first four feature rows use the same
  DINO checkpoint. In the last row we apply the two readouts
  to a randomly initialized ConvNeXt.}
  \label{fig:dino_pca_strategies}
\end{figure*}

\begin{figure*}[tp]
  \centering
  \includegraphics[width=\linewidth]{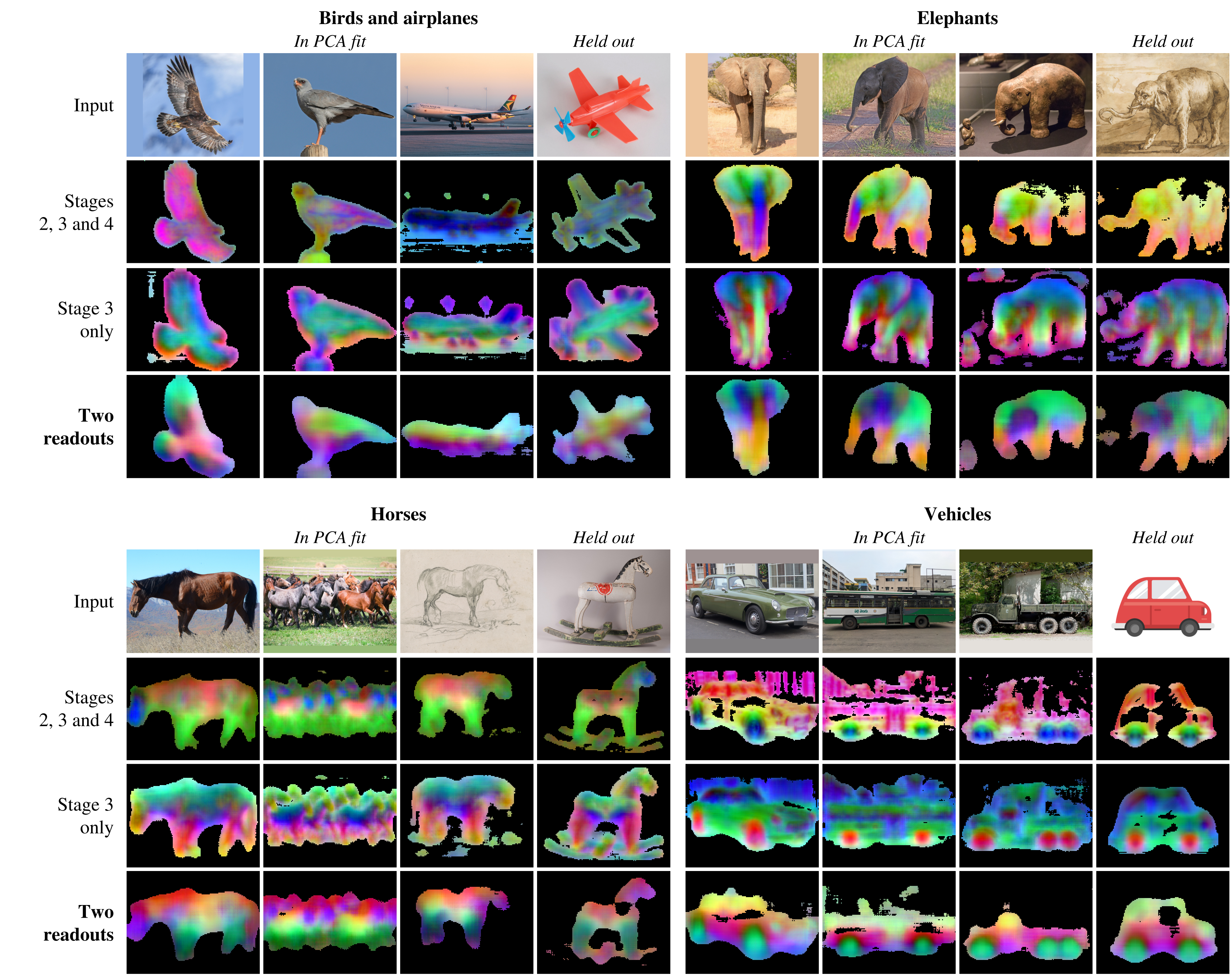}
  \caption{\textbf{Where do the masks break?}
  We show the remaining four images in each group from
  \cref{fig:dino_pca}. Look at the truck and the drawing
  of the red car. Stage~3 fills in more of the body but
  also keeps the background around the truck. The two
  readouts remove much of that background and leave a
  hole in the drawing. The rightmost image in each group
  was held out of both PCA fits.}
  \label{fig:dino_pca_exits}
\end{figure*}

\paragraph{From features to colors.}
Each group contains eight images, four in \cref{fig:dino_pca}
and four in \cref{fig:dino_pca_exits}. Birds and airplanes form
one group. We fit both PCAs on six images, the first three
in each figure, and project the two remaining images onto
those axes.
We use the same split for both looped models. The pass
and readout comparisons in
\cref{fig:dino_pca_passes,fig:dino_pca_strategies}
revisit the images in \cref{fig:dino_pca}.

We threshold the first principal component at zero and take
the side that touches less of the image border as the
foreground. We use the first three components of a second
PCA on foreground features as the red, green and blue
channels. We fit the axes separately for each backbone,
readout and group. To follow a part across rows, look
at its location. Its color can change with the axes.

For \method{}, we run the network on shifted windows at two
input sizes, $224{\times}288$ and $448{\times}576$, and on
mirrored images. We bring the maps back into alignment and
average them on a $112{\times}144$ grid. We standardize each
channel using statistics from 256 ImageNet training images.
We use no learned upsampler or image guidance.

\paragraph{When should we read the mask?}
For the mask, we run stage~3 four times and pass its output
through stage~4 once. For the colors, we run stage~3 six
times and stage~4 three times.
Consider the red car in \cref{fig:dino_pca_passes}.
In the \emph{No early exit} row, a gap opens between the
wheels. In the \emph{Last pass} row, little of the body
remains. For the first elephant, the differences between
the three masks are much smaller. On our development images, running stage~4 for
additional passes tended to remove more of the object.
Averaging over passes gave no visible improvement over
stopping early.

\paragraph{How much does preprocessing matter?}
Before the second PCA, we use the same six fitting images
to estimate the difference between the mean foreground
and background features for each group. We project out
this direction, subtract each image's mean foreground
feature and scale each feature vector to unit length.
On the examples in \cref{fig:dino_pca}, subtracting the
image mean alone gave much the same colors. The choice
of pass made a larger difference to the maps.

\paragraph{Could we simply use stage~3?}
For vehicles, the last pass of stage~3 works about as well
as our two readouts. In fact, it fills in more of the
red car (\cref{fig:dino_pca_strategies}). On the eagle
flying just above the water, however, it also keeps much
of the water. Concatenating the final features of
stages~2, 3 and~4 introduces speckle in the background
and holes in smooth surfaces. Compared with concatenation,
the two readouts give somewhat more consistent colors
for heads, legs and wheels across images. We see little
difference on horses.

We also tried a spectral embedding of a nearest-neighbor
graph over features from the six fitting images.
The wheels stand out in much the same shade of pink on
all four vehicles. On the birds and airplanes, however,
the colors tend to follow the outline. We see little
improvement in the masks.

\paragraph{What does an untrained network pick up?}
The randomly initialized ConvNeXt outlines three of the
four horses in \cref{fig:dino_pca_strategies}. It does
poorly on most of the other images. On the two elephants
standing side by side, for instance, almost the entire
map is black. A recognizable outline alone tells us little
about what the network has learned.

\paragraph{How did we choose the settings?}
We chose the settings on 24 photographs of cows, dogs and
sheep and fixed them before making \cref{fig:dino_pca}.
In an earlier analysis of the groups shown there, we had
already tried the first pass of stage~4, per-image centering
and unit normalization. For the looped ViT, we tried fewer
settings on the same development images. We use its fifth
pass, five input sizes and the same three preprocessing
steps before the second PCA.

\begin{figure*}[tp]
  \centering
  \includegraphics[width=\linewidth]{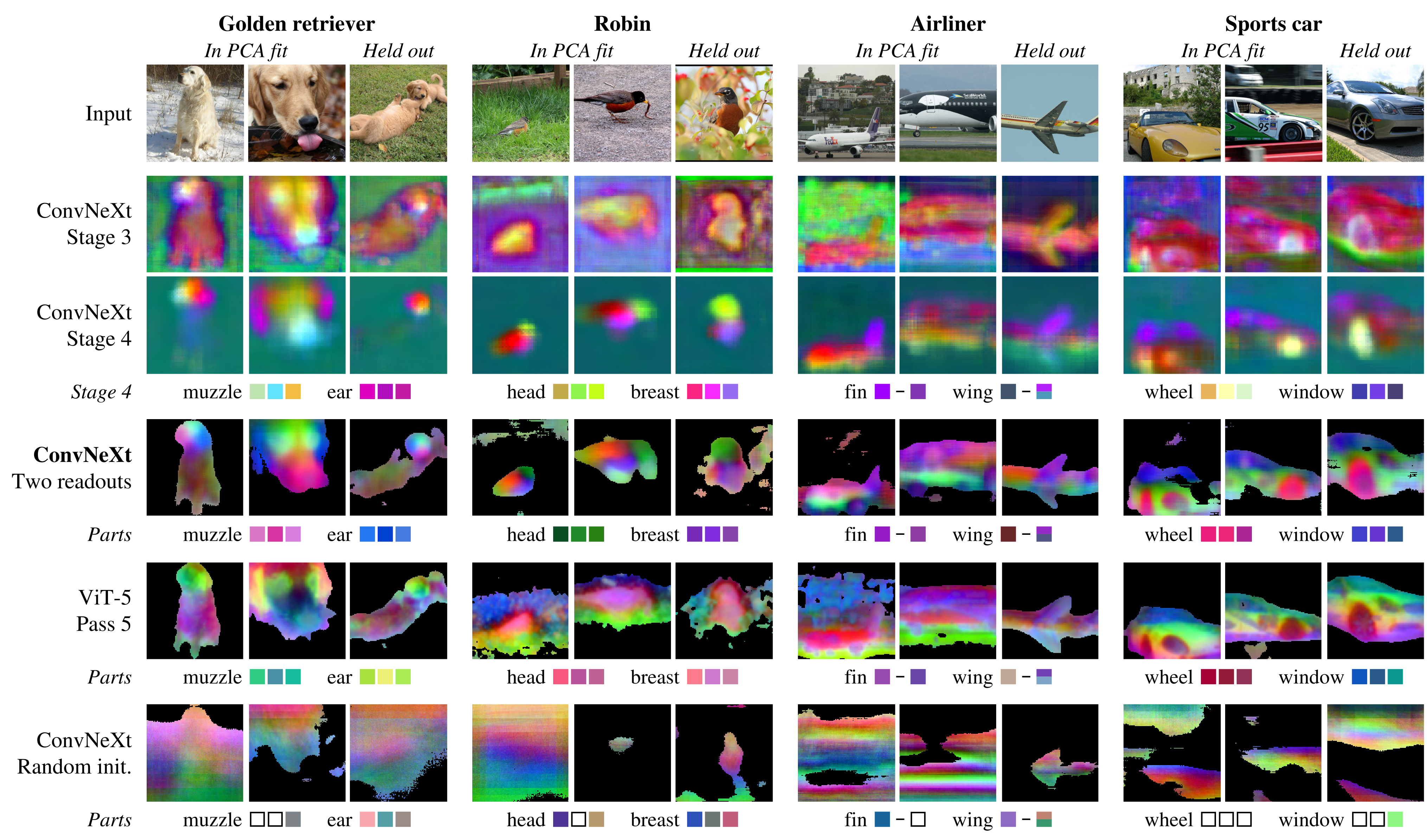}
  \caption{\textbf{The same part can keep its color across photographs.}
  In the two-readout row, the retrievers' ears appear blue
  and the wheels of the sports cars pink. The two wings of
  the held-out airliner take different colors.
  Read each set of swatches in image order. A dash marks a
  part out of view, an empty square a window mostly outside
  the mask, and a split square the two wings of one plane.
  The first swatches refer to stage~4 alone. Compare colors
  within a row and category.}
  \label{fig:dino_pca_imagenet}
\end{figure*}

\paragraph{Do the same parts keep their colors on ImageNet?}
We apply the same readouts to ImageNet photographs
(\cref{fig:dino_pca_imagenet}). For each category, we chose
two parts and sampled one point per visible part in each
of the three $224{\times}224$ crops shown. An AI agent
placed the points after viewing the maps. We then kept
the locations fixed across all rows. We chose the fin
and wing of the airliner specifically to show a failure.
The held-out airliner is the one exception to the
single-point rule. We sample both wings.

We average the colors in an $11{\times}11$ window centered
on each point, excluding pixels outside the mask.
We leave the square empty if more than half the window
falls outside the mask. For the two unmasked rows, we
sample only the stage~4 map.

\paragraph{What do the maps tell us?}
Fine parts such as tusks and tails blur, and the mask can
break at the trunk of an elephant or the neck of a horse in
a drawing or a statue (\cref{fig:dino_pca_exits}). We compare
one trained model per backbone and one random initialization
by eye. We do not yet know why stopping stage~3 early helps
on some images or whether an intermediate block of a
feedforward ConvNeXt would work just as well.

\section{Shape and texture across passes}
\label{sec:cue_conflict}

\begin{figure*}[t]
  \centering
  \includegraphics[width=\linewidth]{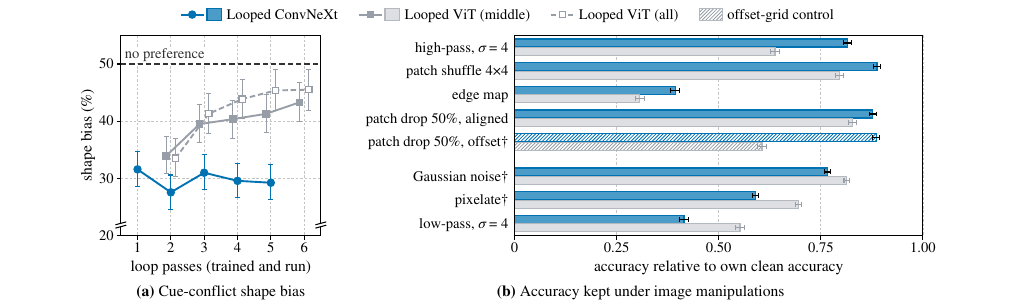}
\caption{\textbf{Shape bias and sensitivity to image manipulations.}
(a) On 1,200 cue-conflict images, we measure how often
predictions follow shape among those that agree with
either shape or texture.
Each point represents a separately trained model evaluated
at its training depth.
With more passes, both looped ViTs increasingly favor shape,
while the shape bias of \method{} stays near 30\%.
All models still favor texture.
(b) We report the fraction of clean accuracy retained on
10,000 ImageNet validation images for the four-pass
\method{} and the six-pass looped ViT (middle).
Compare the first and last rows. ConvNeXt retains more
accuracy when we remove low frequencies, and the ViT
when we remove high frequencies.
Now compare the two patch-drop experiments.
Shifting the masking grid relative to the ViT's patch
boundaries reduces its retained accuracy from 83\% to
61\%, while ConvNeXt's remains nearly unchanged.}
  \label{fig:cue_conflict}
\end{figure*}

\begin{table}[t]
  \centering\small
  \caption{\textbf{Shape bias (\%) at the trained pass count.}
  ViT-5 repeats either the middle four blocks or all six. A dash indicates an unreported cue-conflict result.}
  \label{tab:cue_conflict}
  \setlength{\tabcolsep}{3pt}
  \begin{tabular*}{\linewidth}{@{\extracolsep{\fill}}lrrrrrr@{}}
  \toprule
  Training passes & 1 & 2 & 3 & 4 & 5 & 6 \\
  \midrule
  ConvNeXt (LC-U) & 32 & 28 & 31 & 30 & 29 & --- \\
  ViT-5, middle & --- & 34 & 40 & 40 & 41 & 43 \\
  ViT-5, full & --- & 34 & 41 & 44 & 45 & 46 \\
  \bottomrule
  \end{tabular*}
\end{table}

Following Geirhos et al.~\cite{geirhos2019imagenet}, we map ImageNet predictions to 16 categories and keep the 1,200 images for which shape and texture suggest different categories.
If $S$ predictions agree with shape and $T$ with texture, we report $S/(S+T)$.
We exclude predictions that match neither cue.

\paragraph{Training with more passes.}
We train a separate model for each pass count, using one seed per configuration and the training recipe for each backbone.
From two to five passes, shape bias rises from 34\% to 41\% when we repeat the middle four ViT-5 blocks and from 34\% to 45\% when we repeat all six.
Over the same range, ConvNeXt goes from 28\% to 29\% (\cref{tab:cue_conflict}).
Both ViTs follow shape more often than ConvNeXt at every shared pass count, although all three still favor texture.

\paragraph{Running the same weights for more passes.}
What if we take a trained ConvNeXt and run it for one or two extra passes?
Shape bias rises by 2--5 percentage points while clean accuracy changes little on a subset of 2,000 ImageNet validation images.
Most of this increase comes from a drop in the number of texture predictions.

\begin{table}[t]
  \centering\small
  \caption{\textbf{How much accuracy survives each image transformation?}
  We divide top-1 accuracy after each transformation by the same model's clean accuracy on the same 10,000 images.
  For noise and pixelation we average the ratios over five severity levels.
  Bold marks the higher fraction in each row.}
  \label{tab:visual_cues}
  \setlength{\tabcolsep}{2.5pt}
  \begin{tabular*}{\linewidth}{@{\extracolsep{\fill}}lrr@{}}
  \toprule
  Transformation & ConvNeXt & ViT\\
  \midrule
  High-pass filter ($\sigma=4$) & \textbf{0.82} & 0.64\\
  Low-pass filter ($\sigma=4$) & 0.41 & \textbf{0.55}\\
  Edge maps & \textbf{0.39} & 0.31\\
  Gaussian noise & 0.77 & \textbf{0.81}\\
  Pixelation & 0.59 & \textbf{0.70}\\
  \midrule
  Shuffle ($4{\times}4$ tiles) & \textbf{0.89} & 0.80\\
  Drop 50\% of patches (aligned) & \textbf{0.88} & 0.83\\
  \midrule
  \multicolumn{3}{@{}l}{\emph{Tile grid offset from the ViT patch grid}}\\
  Shuffle ($16{\times}16$ pixels per tile) & \textbf{0.27} & 0.02\\
  Drop 50\% of patches & \textbf{0.89} & 0.61\\
  \bottomrule
  \end{tabular*}
\end{table}

\paragraph{Which image details matter?}
We use the four-pass ConvNeXt and the six-pass ViT, which have comparable parameter counts and forward costs.
On these 10,000 images, their clean top-1 accuracies are 81.3\% and 79.4\%, respectively.
ConvNeXt retains more of its accuracy when we keep only edges or shuffle tiles.
The ViT retains more when we blur or pixelate the image (\cref{tab:visual_cues}).
These results complement the cue-conflict experiment. Filtering changes the spatial frequencies available to the classifier, while cue conflict tests which label it chooses when shape and texture disagree.

\paragraph{Where do the tile boundaries fall?}
When we drop half the patches, ConvNeXt retains 88\% of its clean accuracy and the ViT 83\%.
With the tiles offset from the ViT's patch grid, ConvNeXt retains 89\% and the ViT 61\%.
The difference is also pronounced when we shuffle offset $16{\times}16$ tiles.
Both classifiers lose most of their accuracy, with ConvNeXt retaining 27\% and the ViT just 2\%.

\section{Feature diversity and class selectivity in supervised Looped ConvNeXt}
\label{sec:suppfeatures}
\vspace{2mm}\noindent\textbf{Models and comparisons.}
How do spatial responses and class preferences change as a supervised model reuses its blocks? Following ConvNeXt V2~\cite{woo2023convnextv2}, we examine activation maps, channel-wise cosine distance, and class selectivity.

We compare the final LC-U4 checkpoint (40 block executions) with two public ConvNeXt V2-Tiny checkpoints~\cite{convnextv2code}, one after FCMAE pretraining and one after ImageNet fine-tuning (18 executions each). All three models have the same stage widths. Differences in training objectives and execution depths prevent us from attributing differences in their features to weight sharing alone.

\vspace{2mm}\noindent\textbf{Matched inputs and sampling locations.}
We measure channel diversity immediately before GRN (after GELU) and after GRN on the same 1,000 validation images, one per class. We measure class selectivity at each residual-block output on all 50,000 validation images. We index each execution of a shared block separately and plot position $i$ as $(i-1)/(N-1)$ for $N$ total executions. Stage boundaries can thus fall at different horizontal positions across models.

\begin{figure*}[t]
\centering
\includegraphics[width=0.70\textwidth]{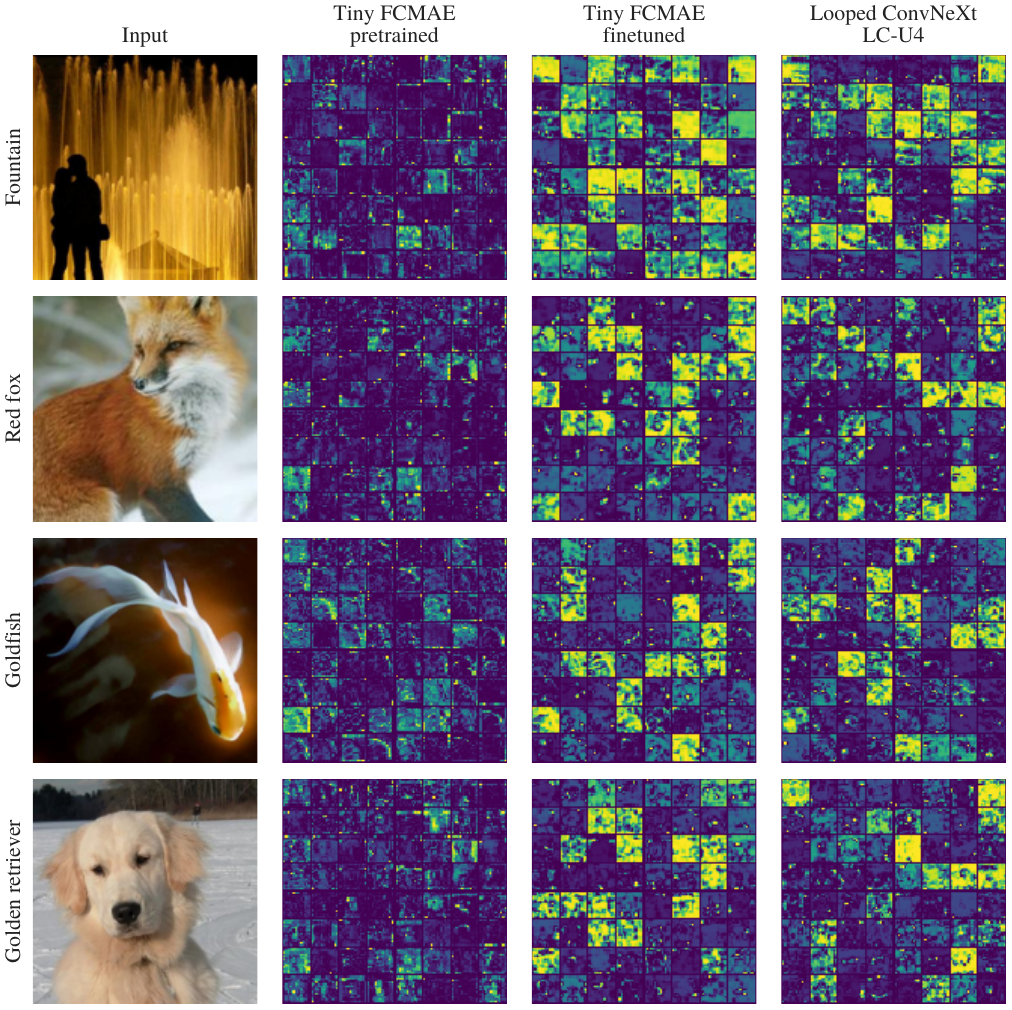}
  \caption{\textbf{Diverse stage-three responses with shared convolutional blocks.} Columns show the input image, Tiny FCMAE encoder, Tiny FCMAE fine-tuned model, and supervised LC-U4. Rows show fountain, red fox, goldfish, and golden retriever. Each mosaic displays channels 0--63 of the final stage-three post-GRN features, using an independent per-channel min--max scaling.}
\label{fig:featureactivations}
\end{figure*}

\vspace{2mm}\noindent\textbf{Spatial activation patterns.}
\Cref{fig:featureactivations} shows the first 64 channels after the last GRN in stage three for four examples from the ConvNeXt V2 analysis~\cite{woo2023convnextv2}. Because we scale each channel separately, the mosaics illustrate spatial patterns but do not convey relative response magnitudes.

\begin{figure}[t]
\centering
\includegraphics[width=\linewidth]{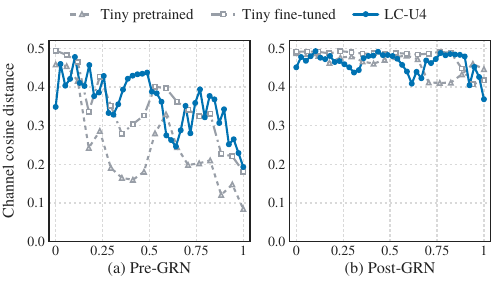}
  \caption{\textbf{Channel diversity before and after GRN.} We average channel cosine distance over the same 1,000 validation images (a) before and (b) after GRN. The horizontal axis gives the normalized block execution index $(i-1)/(N-1)$, with $N=40$ for LC-U4 and $N=18$ for each Tiny model.}
\label{fig:featurecosine}
\end{figure}

\vspace{2mm}\noindent\textbf{Channel-wise diversity across executed depth.}
Following ConvNeXt V2~\cite{woo2023convnextv2}, we flatten each spatial channel map $X_i$ of $X\in\mathbb R^{H\times W\times C}$ and compute channel-wise cosine distance
\begin{equation}
 D(X)=\frac{1}{C^2}\sum_{i,j=1}^{C}\frac{1-\cos(X_i,X_j)}{2}.
\label{eq:suppchanneldistance}
\end{equation}
We average $D(X)$ across images. Higher values indicate more varied channel directions. At the end of stage three, the post-GRN distance is 0.479 for LC-U4 and 0.489 for fine-tuned Tiny. At the end of stage four, these distances fall to 0.368 and 0.418, respectively (\cref{fig:featurecosine}).

\vspace{2mm}\noindent\textbf{Category specialization in the final stage.}
For each channel, we compute image activity as the spatial mean of the rectified residual-block output. Let $\mu_{\max}$ be the largest class mean activity and $\mu_{\mathrm{rest}}$ the equally weighted mean over the remaining 999 classes. The class selectivity index~\cite{morcos2018directions} is
\begin{equation}
 \mathrm{CSI}=\frac{\mu_{\max}-\mu_{\mathrm{rest}}}
 {\mu_{\max}+\mu_{\mathrm{rest}}}.
\label{eq:suppcsi}
\end{equation}
Higher values indicate a stronger preference for one class. We exclude nonresponding channels with undefined CSI before computing the channel mean and median at each execution.

\begin{figure}[t]
\centering
\includegraphics[width=\linewidth]{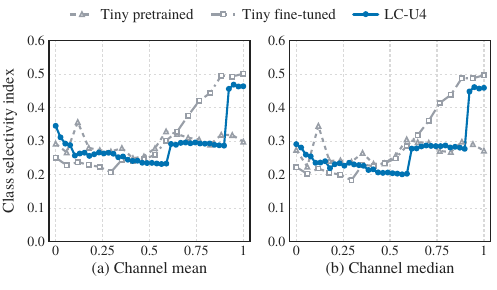}
  \caption{\textbf{Class selectivity across block executions.} We report (a) the mean and (b) the median class selectivity index across responding channels, using 50 validation images per class. Both panels use the normalized block execution index from \cref{fig:featurecosine}.}
\label{fig:featurecsi}
\end{figure}

Between the ends of stages three and four, mean CSI rises from 0.287 to 0.464 for LC-U4, an increase of 0.177 compared with 0.009 for pretrained Tiny and 0.058 for fine-tuned Tiny. The LC-U4 median rises from 0.277 to 0.459 (\cref{fig:featurecsi}). The increase is largest for LC-U4, although fine-tuned Tiny has the highest final mean (0.502).

\section{Training cost and inference considerations}
\label{sec:suppcompute}

\subsection{How much does training cost?}
\label{sec:trainingcost}

How much computation do we save by training a smaller
looped model from scratch? We compare the cost of direct
supervision with that of FCMAE pretraining followed by
standard fine-tuning.

We estimate the total training cost as
\begin{equation}
C_{\mathrm{train}} \approx 3N\big(E_{\mathrm{PT}} F_{\mathrm{PT}} +
                                    E_{\mathrm{FT}} F_{\mathrm{FT}}\big),
\label{eq:totalcost}
\end{equation}
where $N=1{,}281{,}166$ is the number of training images. $E$ and $F$ denote epochs and forward FLOPs per image for pretraining (PT) and supervised training or fine-tuning (FT). With direct supervision, $E_{\mathrm{PT}}=0$. We count a training step as three forward passes, excluding validation, optimizer steps, and EMA updates.

We assume 1,600 epochs of FCMAE pretraining in JAX~\cite[Appendix A.2]{woo2023convnextv2}. Masking preserves tensor shapes, so we count the entire encoder without its classifier and a dense decoder with a projection, one width-512 block, and a pixel prediction layer.

\begin{table}[t]
  \caption{\textbf{Estimated training cost from scratch.} We compare 300 supervised epochs for \method{} with 1,600 epochs of FCMAE pretraining and 600 of standard fine-tuning~\cite{woo2023convnextv2}. The FCMAE accuracies are published references. LC-F uses
  the original ImageNet files. One EFLOP is $10^{18}$ FLOPs.}
  \label{tab:traincost}
  \centering\small
  \setlength{\tabcolsep}{4pt}
  \begin{tabular}{@{}lrr@{}}
  \toprule
  Model / training route & Top-1 (\%) & EFLOPs\\
  \midrule
  V2-Atto / FCMAE & \textbf{76.7} & 5.79\\
  LC-A / supervised & 76.37 & 5.08\\
  \midrule
  V2-Femto / FCMAE & 78.5 & 7.76\\
  LC-F / supervised & \textbf{79.26} & 5.08\\
  \midrule
  V2-Nano / FCMAE & 81.9 & 21.89\\
  LC-N / supervised & \textbf{82.11} & 10.83\\
  \bottomrule
  \end{tabular}
\end{table}

Although LC-N costs more per image, training it for 300
epochs takes an estimated 10.83 EFLOPs, compared with 21.89
for pretraining and fine-tuning standard Nano
(\cref{tab:traincost}). The corresponding savings in training
FLOPs are 50.5\% for LC-N and 34.6\% for LC-F. The accuracy
columns compare different training routes and include
published references (\cref{sec:supprecipes}).

\subsection{How much does repeating a pretrained stage cost?}
Fine-tuning Nano with loops in the last two stages costs an
estimated 9.41 EFLOPs, or 25.65 EFLOPs including pretraining.

\begin{table}[t]
  \caption{\textbf{Estimated ConvNeXt V2 training costs.} Class. and PT give classification and masked-dense pretraining GFLOPs per image. Totals include 1,600 pretraining epochs and the listed fine-tuning schedule. E denotes EFLOPs.}
\label{tab:allcosts}
\centering\small
\begin{tabular}{@{}lcccr@{}}
\toprule
Model & Class. G & PT G & FT epochs & Total E\\
\midrule
Atto & 0.55 & 0.74 & 600 & 5.79\\
Femto & 0.78 & 0.97 & 600 & 7.76\\
Pico & 1.37 & 1.56 & 600 & 12.75\\
Nano & 2.45 & 2.64 & 600 & 21.89\\
Tiny & 4.46 & 4.66 & 300 & 33.76\\
\bottomrule
\end{tabular}
\end{table}

We assign the same pretraining cost to standard and looped models at each scale (\cref{tab:allcosts,tab:loopedftcosts}). All additional cost comes from fine-tuning. For Nano, restricting repetition to the last two stages saves 1.57 EFLOPs relative to uniform repetition, while still adding 3.77 EFLOPs over standard fine-tuning.

\begin{table}[t]
  \caption{\textbf{Estimated looped FCMAE training costs.} U and L denote $(2,2,2,2)$ and $(1,1,2,2)$. FT G is forward GFLOPs per fine-tuning image. $\Delta$ is the increase in total EFLOPs over \cref{tab:allcosts}, computed before rounding.}
\label{tab:loopedftcosts}
\centering\small
\setlength{\tabcolsep}{3pt}
\begin{tabular}{@{}lrrrr@{}}
\toprule
Model & FT G & FT E & Total E & $\Delta$ E\\
\midrule
Atto U & 1.058 & 2.440 & 6.967 & +1.178\\
Nano U & 4.758 & 10.972 & 27.220 & +5.333\\
Nano L & 4.079 & 9.406 & 25.653 & +3.767\\
Tiny U & 8.722 & 10.057 & 38.684 & +4.920\\
\bottomrule
\end{tabular}
\end{table}

\subsection{When do fewer FLOPs translate into faster inference?}
Modern GPUs have highly optimized kernels for attention~\cite{shah2024flashattention3}.
How efficiently would our ConvNet have to run to match the ViT's inference time?
Consider LC-11.9 (4.46 GFLOPs) and the six-pass middle-loop ViT-5 (10.11 GFLOPs) in \cref{tab:transformers,tab:capacity}.
At the same batch size, the ConvNet would match the ViT's latency at just $4.46/10.11 \simeq 44\%$ of the ViT's effective FLOP rate.
Here we divide the FLOP count for a batch by the time for the entire forward pass. This is a break-even calculation. Actual latencies depend on the hardware and implementation.

One lesson from FlashAttention is that it pays to move less data.
By computing attention in tiles, it avoids writing the full attention matrix to GPU memory~\cite{dao2022flashattention}.
In a looped ConvNet, we reuse the same weights on every pass, but the feature maps change each time.
Reading and writing these maps can be costly even for an operation as cheap in FLOPs as a depthwise convolution~\cite{chen2023fasternet}.
One opportunity is to fuse the depthwise convolution and the normalization that follows it, saving a write and a read of the intermediate feature map on every pass.

\section{Running a trained model for more passes}
\label{sec:extra_passes}

\begin{figure*}[t]
  \centering
  \begin{minipage}[b]{0.59\linewidth}
    \centering
    \includegraphics[width=\linewidth]{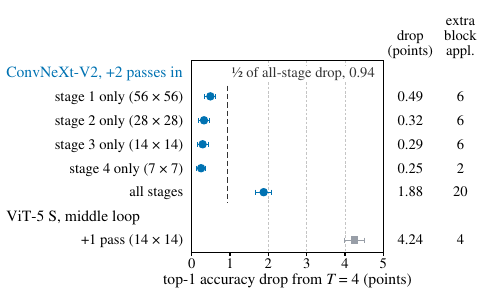}\par
    \small (a) ImageNet accuracy with extra passes
  \end{minipage}\hfill
  \begin{minipage}[b]{0.39\linewidth}
    \centering
    \includegraphics[width=\linewidth]{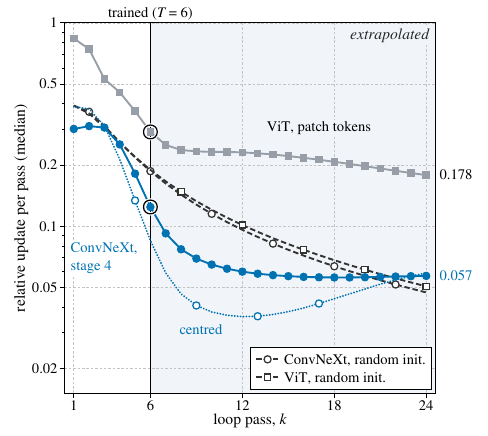}\par
    \small (b) Change in DINO features per pass
  \end{minipage}
  \caption{\textbf{What changes beyond the training depth?}
  (a) We add two passes to one or all stages of a supervised
  ConvNeXt and one pass to the middle four blocks of ViT-5.
  Both were trained for four passes. The columns on the right
  give the drop in top-1 accuracy and the number of additional
  block applications. The dashed line marks half the drop
  from extending all four stages.
  (b) We plot the median relative update for two DINO models
  trained for six passes and evaluated for up to 24. The rings mark
  the training depth. Dashed curves show randomly initialized
  networks of the same architectures. For the dotted curve,
  we subtract the dataset-mean token from the ConvNeXt
  features. The vertical axis is logarithmic.}
  \label{fig:stage}
  \label{fig:step}
\end{figure*}

\paragraph{Which stage is most sensitive?}
We take LC-U4 and increase the number of passes from four
to six, keeping all other stages at four. The largest drop
is 0.49 points in stage~1 (\cref{fig:stage}a).
Even in this case the drop is only about a quarter of the
1.88 points we lose when we extend all four stages together.
The first three stages each contain three distinct blocks,
while the last contains one. Two extra passes therefore
add six block applications in each of the first three
experiments and only two in the fourth. Comparing stages~1
and~3 gives a useful control. Both execute six additional
blocks, yet the drop in stage~3 is only 0.29 points.

For reference, one additional pass through the middle
four ViT-5 blocks costs 4.24 points. The comparison uses different numbers of extra passes
and block executions for the two architectures. Each drop is relative to the same
checkpoint evaluated at its own training depth.

\paragraph{What if we remove a pass?}
For the LC-A experiment, we vary the number of passes
through stage~3 from one to twelve. We use the final raw
weights in BF16 and keep the classifier fixed. At six
passes, the training depth, top-1 accuracy is 76.314\%.
At five passes it is 76.276\%. \Cref{tab:allconfigs} reports the
best observed accuracy across training (76.37\%).

\paragraph{Does one more pass still change the features?}
Let $x_k$ be the spatial feature map after pass $k$.
For each of 10,000 validation images we compute
\[
  \delta_k=\frac{\| x_k-x_{k-1}\|}
                  {\| x_{k-1}\|}.
\]
We report the median across images (\cref{fig:step}b).
In ConvNeXt we vary only stage~4 and keep stages~1--3
at six passes. In ViT-5 we measure the patch tokens.
The $k$-NN experiment varies all ConvNeXt stages and
uses the ViT class token.

At the training depth, the median update in ConvNeXt is
$0.67$ times that of its randomly initialized counterpart.
For the ViT the ratio is $1.54$. By pass~12, the ConvNeXt
update has roughly halved. It then levels off, reaching
0.057 at pass~24. After centering, the update also falls
initially but rises again at later passes. The ViT update
falls from 0.291 at pass~6 to 0.178 at pass~24.

Relative updates shrink even in the randomly initialized
networks. A larger feature norm alone can reduce this ratio.
We therefore draw no conclusion about convergence to a fixed
point from these curves.

\section{Spatial reach and early exits in looped denoisers}
\label{sec:supp_hourglass}

\subsection{Distinct blocks and passes at a fixed parameter budget}
\label{sec:gen_budget}

For the 104M hourglass ConvNeXt, we can run six blocks
four times or three blocks eight times. Either way,
we execute 24 blocks in the loop (\cref{tab:gen_passes}).
With six narrower blocks, the cost per evaluation barely
changes from the original $3{\times}4$ model. Running
the original blocks twice as often raises the cost from
18.28 to 28.47 GFLOPs. We use the eight-pass run to
compare allocations within ConvNeXt. We have no
corresponding eight-pass SiT run.

For the four-pass model at 800K iterations and the
eight-pass model at 500K in \cref{fig:gen_curves}c,d,
the products of training iterations and forward GFLOPs are
$800{,}000\times18.28$ and $500{,}000\times28.47$.
These estimates differ by less than 3\% at a common batch
size. They exclude differences in backward cost and hardware
utilization. We use the 50-step ODE sampler to follow
training and the 250-step SDE sampler for the final
50,000-sample evaluation in \cref{tab:gen_passes}.

\paragraph{Guidance scales.}
For the 400K results in \cref{tab:generation}, we select
the guidance scale for each model using FID-10K. For the
104M isotropic models, we perform this selection at 300K.
For the 800K comparisons in \cref{tab:generation,tab:gen_passes},
we use $w=1.75$ for all models. The teaser reports the separately
selected scales for the three-block hourglass models. At
$w=1.875$, SiT reaches 4.89 FID, compared with 4.91 at $w=1.75$. The paired
qualitative examples in \cref{fig:gen_pairs} use $w=3$
in the guided rows.

\begin{table*}[t]
  \centering
  \caption{\textbf{What do four more passes buy?}
  Doubling the passes through three blocks lowers FID by 2.03 without guidance and by 0.05 with guidance ($w=1.75$).
  The first two rows repeat the hourglass ConvNeXt entries
  in \cref{tab:generation}. All three settings use 50,000 samples
  and the same 250-step SDE sampler. Bold marks the lowest FID
  in each column.}
  \label{tab:gen_passes}
  \small
  \setlength{\tabcolsep}{2.3pt}
  \renewcommand{\arraystretch}{1.035}
  \setlength{\aboverulesep}{1.8pt}
  \setlength{\belowrulesep}{1.8pt}
  \begin{tabular*}{\linewidth}{@{\extracolsep{\fill}}lcrrr rrrr rrr@{}}
    \toprule
    & & & & & \multicolumn{2}{c}{FID-50K$\downarrow$} & \multicolumn{2}{c}{IS$\uparrow$} & \multicolumn{3}{c}{Other metrics (no CFG)} \\
    \cmidrule(lr){6-7}\cmidrule(lr){8-9}\cmidrule(l){10-12}
    Variant & $d{\times}r$ & Block executions & Params (M) & GFLOPs & No CFG & CFG & No CFG & CFG & sFID$\downarrow$ & Prec.$\uparrow$ & Rec.$\uparrow$ \\
    \midrule
    \multicolumn{12}{@{}l@{}}{\GenTableBand{\textbf{$\sim$104M parameters}\enspace $\cdot$\enspace \textbf{800K iterations}\enspace $\cdot$\enspace Hourglass ConvNeXt}} \\
    \addlinespace[1.5pt]
    Baseline & $3{\times}4$ & 12 & 103.53 & 18.28 & 18.93 & 3.80 & 77.7 & 273.8 & 7.17 & 0.629 & 0.643 \\
    \GenPairRule
    More blocks & $6{\times}4$ & 24 & 105.76 & 18.26 & 18.68 & 3.82 & 79.0 & 273.5 & 7.35 & 0.624 & 0.638 \\
    More passes & $3{\times}8$ & 24 & 103.53 & 28.47 & \textbf{16.90} & \textbf{3.75} & 84.2 & 279.8 & 6.87 & 0.637 & 0.642 \\
    \bottomrule
  \end{tabular*}
\end{table*}

\begin{figure*}[t]
  \centering
  \includegraphics[width=\linewidth]{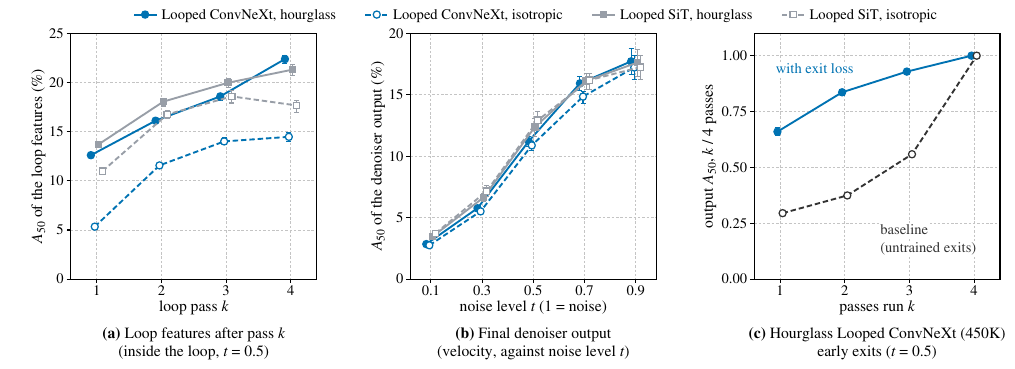}
  \caption{\textbf{Repeated passes widen the receptive field
  inside the loop. As the image emerges from noise, the
  denoiser's prediction becomes more local.}
  $A_{50}$ is the percentage of the $32{\times}32$ input
  latent grid accounting for half the input-gradient magnitude.
  We measure it for (a) a central feature inside the loop
  at $t=0.5$ and (b) the predicted velocity at different
  noise levels. (c) For each 450K hourglass ConvNeXt,
  we divide the output $A_{50}$ after $k$ passes by its
  value after four passes at $t=0.5$.}
  \label{fig:gen_field}
\end{figure*}

\subsection{How does spatial reach change during generation?}
\label{sec:gen_field}
We first fix the noisy input at $t=0.5$ and follow a
central feature through the loop (\cref{fig:gen_field}a).
From the first to the fourth pass, its field grows from
12.6\% to 22.4\% of the grid in the hourglass ConvNeXt
and from 13.7\% to 21.3\% in the hourglass SiT.

Where we measure the field matters. After four passes,
the hourglass ConvNeXt has a wider field inside the loop
than its isotropic counterpart (22.4\% vs.\ 14.5\%).
Yet the fields of their velocity predictions cover nearly
identical areas (11.2\% vs.\ 10.9\%).

Now read \cref{fig:gen_field}b from right to left. As the
image emerges from noise, the field of the predicted
velocity narrows in all four models, from 17--18\% of
the grid at $t=0.9$ to 3--4\% at $t=0.1$.

\begin{table*}[t]
  \centering
  \caption{\textbf{Stopping the hourglass ConvNeXt early.}
We run $k$ of four middle passes at every denoising step. Each entry reports FID-10K$\downarrow$ (IS$\uparrow$) with a 50-step ODE sampler.
  Bold marks the lower FID in each comparison. G denotes GFLOPs per evaluation. At 450K both models train equally long. In the second comparison, only the model with the exit loss receives 50K extra iterations.}
  \label{tab:elastic_hourglass}
  \small
  \setlength{\tabcolsep}{5pt}
  \renewcommand{\arraystretch}{1.0}
  \begin{tabular*}{\linewidth}{@{\extracolsep{\fill}}lr rr rr@{}}
  \toprule
  & & \multicolumn{2}{c}{Without guidance} & \multicolumn{2}{c}{With guidance} \\
  \cmidrule(lr){3-4}\cmidrule(l){5-6}
  Passes $k$ & G & Baseline & Exit loss & Baseline & Exit loss \\
  \midrule
  \multicolumn{6}{@{}l}{\emph{Both models at 450K iterations, $w=1.875$}} \\
  4 (trained) & 18.28 & \textbf{27.63} (64.7) & 28.09 (63.8) & \textbf{6.97} (250.9) & 6.98 (251.8) \\
  3 & 15.74 & 121.11 (13.2) & \textbf{31.72} (57.6) & 49.68 (63.8) & \textbf{7.22} (237.5) \\
  2 & 13.19 & 176.34 (7.0) & \textbf{43.32} (42.6) & 134.46 (12.9) & \textbf{8.94} (196.2) \\
  1 & 10.64 & 198.96 (5.5) & \textbf{71.39} (23.9) & 174.41 (7.5) & \textbf{20.51} (107.6) \\
  \midrule
  \multicolumn{6}{@{}l}{\emph{Baseline at 800K iterations, exit loss at 850K, $w=1.75$}} \\
  4 (trained) & 18.28 & \textbf{23.80} (75.6) & 24.07 (74.8) & \textbf{6.18} (263.1) & 6.19 (263.0) \\
  3 & 15.74 & 126.59 (12.4) & \textbf{27.40} (67.4) & 63.82 (47.2) & \textbf{6.51} (247.7) \\
  2 & 13.19 & 180.70 (6.4) & \textbf{39.43} (49.1) & 150.69 (9.9) & \textbf{8.34} (202.0) \\
  1 & 10.64 & 199.69 (5.2) & \textbf{69.12} (25.1) & 182.13 (6.5) & \textbf{21.46} (105.2) \\
  \bottomrule
  \end{tabular*}
\end{table*}

\subsection{Can we stop the denoiser early?}
\label{sec:exit_loss}
Starting at 400K, we train for another 50K iterations
with or without an extra flow-matching loss at a random
earlier pass. We keep the final loss and add no parameters.
We also fine-tune the 800K checkpoint for 50K iterations
with the exit loss. We use the baseline's guidance scale
in each comparison (\cref{tab:elastic_hourglass}).

At 450K and $t=0.5$, a single pass with the exit loss
recovers more of the four-pass output $A_{50}$ than three
passes without it (66\% vs.\ 56\%, \cref{fig:gen_field}c).
After two passes, the fractions are 84\% and 37\%.

With the 850K model, two passes save 27.8\% of the FLOPs
per evaluation and raise guided FID-10K by 2.15.
Without guidance, stopping even one pass early raises
FID-10K from 24.07 to 27.40.

%% file: main.bbl
\begin{thebibliography}{93}
\providecommand{\natexlab}[1]{#1}
\providecommand{\url}[1]{\texttt{#1}}
\expandafter\ifx\csname urlstyle\endcsname\relax
  \providecommand{\doi}[1]{doi: #1}\else
  \providecommand{\doi}{doi: \begingroup \urlstyle{rm}\Url}\fi

\bibitem[Ai et~al.(2025)Ai, Fan, Hu, Yang, He, and Huang]{ai2025dico}
Yuang Ai, Qihang Fan, Xuefeng Hu, Zhenheng Yang, Ran He, and Huaibo Huang.
\newblock {DiCo}: Revitalizing {ConvNets} for scalable and efficient diffusion modeling.
\newblock In \emph{NeurIPS}, 2025.

\bibitem[Bae et~al.(2025{\natexlab{a}})Bae, Fisch, Harutyunyan, Ji, Kim, and Schuster]{bae2025relaxed}
Sangmin Bae, Adam Fisch, Hrayr Harutyunyan, Ziwei Ji, Seungyeon Kim, and Tal Schuster.
\newblock Relaxed recursive transformers: Effective parameter sharing with layer-wise {LoRA}.
\newblock In \emph{ICLR}, 2025{\natexlab{a}}.

\bibitem[Bae et~al.(2025{\natexlab{b}})Bae, Kim, Bayat, Kim, Ha, Schuster, Fisch, Harutyunyan, Ji, Courville, and Yun]{bae2025mor}
Sangmin Bae, Yujin Kim, Reza Bayat, Sungnyun Kim, Jiyoun Ha, Tal Schuster, Adam Fisch, Hrayr Harutyunyan, Ziwei Ji, Aaron Courville, and Se-Young Yun.
\newblock Mixture-of-recursions: Learning dynamic recursive depths for adaptive token-level computation.
\newblock In \emph{NeurIPS}, 2025{\natexlab{b}}.

\bibitem[Bai et~al.(2019)Bai, Kolter, and Koltun]{bai2019deq}
Shaojie Bai, J.~Zico Kolter, and Vladlen Koltun.
\newblock Deep equilibrium models.
\newblock In \emph{NeurIPS}, 2019.

\bibitem[Bai et~al.(2020)Bai, Koltun, and Kolter]{bai2020mdeq}
Shaojie Bai, Vladlen Koltun, and J.~Zico Kolter.
\newblock Multiscale deep equilibrium models.
\newblock In \emph{NeurIPS}, 2020.

\bibitem[Bansal et~al.(2022)Bansal, Schwarzschild, Borgnia, Emam, Huang, Goldblum, and Goldstein]{bansal2022end}
Arpit Bansal, Avi Schwarzschild, Eitan Borgnia, Zeyad Emam, Furong Huang, Micah Goldblum, and Tom Goldstein.
\newblock End-to-end algorithm synthesis with recurrent networks: Extrapolation without overthinking.
\newblock In \emph{NeurIPS}, 2022.

\bibitem[Boulch(2018)]{boulch2017sharesnet}
Alexandre Boulch.
\newblock Reducing parameter number in residual networks by sharing weights.
\newblock \emph{Pattern Recognit. Lett.}, 103, 2018.

\bibitem[Bringuier et~al.(1999)Bringuier, Chavane, Glaeser, and Fr{\'e}gnac]{bringuier1999horizontal}
V. Bringuier, F. Chavane, L. Glaeser, and Y. Fr{\'e}gnac.
\newblock Horizontal propagation of visual activity in the synaptic integration field of area 17 neurons.
\newblock \emph{Science}, 283\penalty0 (5402), 1999.

\bibitem[Bulat et~al.(2026)Bulat, Ouali, and Tzimiropoulos]{bulat2026one}
Adrian Bulat, Yassine Ouali, and Georgios Tzimiropoulos.
\newblock One block, multiple depths: Recurrent vision transformers with depth-programmed experts.
\newblock \emph{arXiv preprint arXiv:2610.12448}, 2026.

\bibitem[Burzio et~al.(2026)Burzio, Fischer, Elflein, Zhou, de~Lutio, Ren, Huang, Huang, Pollefeys, Leal-Taix{\'e}, Gojcic, and Turki]{burzio2026dejaview}
Alessandro Burzio, Tobias Fischer, Sven Elflein, Qunjie Zhou, Riccardo de Lutio, Jiawei Ren, Jiahui Huang, Shengyu Huang, Marc Pollefeys, Laura Leal-Taix{\'e}, Zan Gojcic, and Haithem Turki.
\newblock {D}{\'e}j{\`a} view: Looping transformers for multi-view {3D} reconstruction.
\newblock \emph{arXiv preprint arXiv:2605.30215}, 2026.

\bibitem[Byra et~al.(2026)Byra, Olszowiec, Stefanski, Gruszczynski, and Presta]{byra2026bvit}
Michal Byra, Pawel Olszowiec, Grzegorz Stefanski, Grzegorz Gruszczynski, and Alberto Presta.
\newblock Investigating single-block recurrence in vision transformers for image recognition.
\newblock \emph{arXiv preprint arXiv:2605.10661}, 2026.

\bibitem[Caron et~al.(2021)Caron, Touvron, Misra, J{\'e}gou, Mairal, Bojanowski, and Joulin]{dino}
Mathilde Caron, Hugo Touvron, Ishan Misra, Herv{\'e} J{\'e}gou, Julien Mairal, Piotr Bojanowski, and Armand Joulin.
\newblock Emerging properties in self-supervised vision transformers.
\newblock In \emph{ICCV}, 2021.

\bibitem[Chen et~al.(2023)Chen, Kao, He, Zhuo, Wen, Lee, and Chan]{chen2023fasternet}
Jierun Chen, Shiu-hong Kao, Hao He, Weipeng Zhuo, Song Wen, Chul-Ho Lee, and S.-H.~Gary Chan.
\newblock Run, don't walk: Chasing higher {FLOPS} for faster neural networks.
\newblock In \emph{CVPR}, 2023.

\bibitem[Chng et~al.(2026)Chng, Chen, Tong, Diao, Cai, Yang, Liu, Lu, Lin, and Huang]{chng2026loopeddit}
Yong~Xien Chng, Tianyi Chen, Wenwen Tong, Haiwen Diao, Zhongang Cai, Lei Yang, Ziwei Liu, Lewei Lu, Dahua Lin, and Gao Huang.
\newblock Looped diffusion transformer.
\newblock \emph{arXiv preprint arXiv:2609.40305}, 2026.

\bibitem[{ConvNeXt V2 Authors}(2023)]{convnextv2code}
{ConvNeXt V2 Authors}.
\newblock {ConvNeXt V2}: Official implementation and training instructions.
\newblock \url{https://github.com/facebookresearch/ConvNeXt-V2}, 2023.
\newblock Official PyTorch implementation.

\bibitem[Dao et~al.(2022)Dao, Fu, Ermon, Rudra, and R{\'e}]{dao2022flashattention}
Tri Dao, Dan Fu, Stefano Ermon, Atri Rudra, and Christopher R{\'e}.
\newblock {FlashAttention}: Fast and memory-efficient exact attention with {IO}-awareness.
\newblock In \emph{NeurIPS}, 2022.

\bibitem[Dehghani et~al.(2019)Dehghani, Gouws, Vinyals, Uszkoreit, and Kaiser]{dehghani2019universal}
Mostafa Dehghani, Stephan Gouws, Oriol Vinyals, Jakob Uszkoreit, and {\L}ukasz Kaiser.
\newblock Universal transformers.
\newblock In \emph{ICLR}, 2019.

\bibitem[Derakhshani et~al.(2026)Derakhshani, Curvo, Burghouts, van~de Meent, and Snoek]{derakhshani2026lift}
Mohammad~Mahdi Derakhshani, Pedro M.~P. Curvo, Gertjan~J. Burghouts, Jan-Willem van~de Meent, and Cees G.~M. Snoek.
\newblock {LiFT}: Loop flow transformers.
\newblock \emph{arXiv preprint arXiv:2610.05538}, 2026.

\bibitem[Dhariwal and Nichol(2021)]{adm}
Prafulla Dhariwal and Alexander Nichol.
\newblock Diffusion models beat {GANs} on image synthesis.
\newblock In \emph{NeurIPS}, 2021.

\bibitem[Ding et~al.(2022)Ding, Zhang, Han, and Ding]{ding2022replknet}
Xiaohan Ding, Xiangyu Zhang, Jungong Han, and Guiguang Ding.
\newblock Scaling up your kernels to {31x31}: Revisiting large kernel design in {CNNs}.
\newblock In \emph{CVPR}, 2022.

\bibitem[Dosovitskiy et~al.(2021)Dosovitskiy, Beyer, Kolesnikov, Weissenborn, Zhai, Unterthiner, Dehghani, Minderer, Heigold, Gelly, Uszkoreit, and Houlsby]{dosovitskiy2021vit}
Alexey Dosovitskiy, Lucas Beyer, Alexander Kolesnikov, Dirk Weissenborn, Xiaohua Zhai, Thomas Unterthiner, Mostafa Dehghani, Matthias Minderer, Georg Heigold, Sylvain Gelly, Jakob Uszkoreit, and Neil Houlsby.
\newblock An image is worth {16x16} words: Transformers for image recognition at scale.
\newblock In \emph{ICLR}, 2021.

\bibitem[Figurnov et~al.(2017)Figurnov, Collins, Zhu, Zhang, Huang, Vetrov, and Salakhutdinov]{figurnov2017sact}
Michael Figurnov, Maxwell~D. Collins, Yukun Zhu, Li Zhang, Jonathan Huang, Dmitry Vetrov, and Ruslan Salakhutdinov.
\newblock Spatially adaptive computation time for residual networks.
\newblock In \emph{CVPR}, 2017.

\bibitem[Geiping et~al.(2025)Geiping, McLeish, Jain, Kirchenbauer, Singh, Bartoldson, Kailkhura, Bhatele, and Goldstein]{geiping2025recurrent}
Jonas Geiping, Sean McLeish, Neel Jain, John Kirchenbauer, Siddharth Singh, Brian~R. Bartoldson, Bhavya Kailkhura, Abhinav Bhatele, and Tom Goldstein.
\newblock Scaling up test-time compute with latent reasoning: A recurrent depth approach.
\newblock In \emph{NeurIPS}, 2025.

\bibitem[Geirhos et~al.(2019)Geirhos, Rubisch, Michaelis, Bethge, Wichmann, and Brendel]{geirhos2019imagenet}
Robert Geirhos, Patricia Rubisch, Claudio Michaelis, Matthias Bethge, Felix~A. Wichmann, and Wieland Brendel.
\newblock {ImageNet}-trained {CNN}s are biased towards texture; increasing shape bias improves accuracy and robustness.
\newblock In \emph{ICLR}, 2019.

\bibitem[Goetschalckx et~al.(2023)Goetschalckx, Govindarajan, Ashok, Ahuja, Sheinberg, and Serre]{goetschalckx2023rt}
Lore Goetschalckx, Lakshmi~Narasimhan Govindarajan, Alekh~Karkada Ashok, Aarit Ahuja, David~L. Sheinberg, and Thomas Serre.
\newblock Computing a human-like reaction time metric from stable recurrent vision models.
\newblock In \emph{NeurIPS}, 2023.

\bibitem[Goyal et~al.(2026)Goyal, Agrawal, Anil, Jain, Paul, and Kusupati]{goyal2026elt}
Sahil Goyal, Swayam Agrawal, Gautham~Govind Anil, Prateek Jain, Sujoy Paul, and Aditya Kusupati.
\newblock {ELT}: Elastic looped transformers for visual generation.
\newblock In \emph{ECCV}, 2026.

\bibitem[Graves(2016)]{graves2016act}
Alex Graves.
\newblock Adaptive computation time for recurrent neural networks.
\newblock \emph{arXiv preprint arXiv:1603.08983}, 2016.

\bibitem[Grill et~al.(2020)Grill, Strub, Altch{\'e}, Tallec, Richemond, Buchatskaya, Doersch, Avila~Pires, Guo, Gheshlaghi~Azar, Piot, Kavukcuoglu, Munos, and Valko]{grill2020byol}
Jean-Bastien Grill, Florian Strub, Florent Altch{\'e}, Corentin Tallec, Pierre~H. Richemond, Elena Buchatskaya, Carl Doersch, Bernardo Avila~Pires, Zhaohan~Daniel Guo, Mohammad Gheshlaghi~Azar, Bilal Piot, Koray Kavukcuoglu, R{\'e}mi Munos, and Michal Valko.
\newblock Bootstrap your own latent: A new approach to self-supervised learning.
\newblock In \emph{NeurIPS}, 2020.

\bibitem[He et~al.(2016)He, Zhang, Ren, and Sun]{he2016resnet}
Kaiming He, Xiangyu Zhang, Shaoqing Ren, and Jian Sun.
\newblock Deep residual learning for image recognition.
\newblock In \emph{CVPR}, 2016.

\bibitem[He et~al.(2022)He, Chen, Xie, Li, Doll{\'a}r, and Girshick]{he2022mae}
Kaiming He, Xinlei Chen, Saining Xie, Yanghao Li, Piotr Doll{\'a}r, and Ross Girshick.
\newblock Masked autoencoders are scalable vision learners.
\newblock In \emph{CVPR}, 2022.

\bibitem[Heusel et~al.(2017)Heusel, Ramsauer, Unterthiner, Nessler, and Hochreiter]{heusel2017ttur}
Martin Heusel, Hubert Ramsauer, Thomas Unterthiner, Bernhard Nessler, and Sepp Hochreiter.
\newblock {GANs} trained by a two time-scale update rule converge to a local nash equilibrium.
\newblock In \emph{NeurIPS}, 2017.

\bibitem[Ho and Salimans(2021)]{cfg}
Jonathan Ho and Tim Salimans.
\newblock Classifier-free diffusion guidance.
\newblock In \emph{NeurIPS Workshop on Deep Generative Models and Downstream Applications}, 2021.
\newblock Extended version: arXiv:2207.12598, 2022.

\bibitem[Horn and Schunck(1981)]{horn1981determining}
Berthold K.~P. Horn and Brian~G. Schunck.
\newblock Determining optical flow.
\newblock \emph{Artif. Intell.}, 17\penalty0 (1--3), 1981.

\bibitem[Ivars~Grimalt(2026)]{ivarsgrimalt2026euler}
Jaume Ivars~Grimalt.
\newblock What extra {Euler} steps reveal about residual networks: Feature dynamics in weight-tied and untied stages.
\newblock \emph{arXiv preprint arXiv:2612.06303}, 2026.

\bibitem[Jeddi et~al.(2026)Jeddi, Ciccone, and Taati]{jeddi2026loopformer}
Ahmadreza Jeddi, Marco Ciccone, and Babak Taati.
\newblock {LoopFormer}: Elastic-depth looped transformers for latent reasoning via shortcut modulation.
\newblock In \emph{ICLR}, 2026.

\bibitem[Jolicoeur et~al.(1986)Jolicoeur, Ullman, and Mackay]{jolicoeur1986curve}
Pierre Jolicoeur, Shimon Ullman, and Marilynn Mackay.
\newblock Curve tracing: A possible basic operation in the perception of spatial relations.
\newblock \emph{Mem. Cognit.}, 14\penalty0 (2), 1986.

\bibitem[Kadkhodaie et~al.(2024)Kadkhodaie, Guth, Simoncelli, and Mallat]{kadkhodaie2024generalization}
Zahra Kadkhodaie, Florentin Guth, Eero~P. Simoncelli, and St{\'e}phane Mallat.
\newblock Generalization in diffusion models arises from geometry-adaptive harmonic representations.
\newblock In \emph{ICLR}, 2024.

\bibitem[Kim et~al.(2016)Kim, Lee, and Lee]{kim2016drcn}
Jiwon Kim, Jung~Kwon Lee, and Kyoung~Mu Lee.
\newblock Deeply-recursive convolutional network for image super-resolution.
\newblock In \emph{CVPR}, 2016.

\bibitem[Kreiman and Serre(2020)]{kreiman2020beyond}
Gabriel Kreiman and Thomas Serre.
\newblock Beyond the feedforward sweep: feedback computations in the visual cortex.
\newblock \emph{Ann. N. Y. Acad. Sci.}, 1464\penalty0 (1), 2020.

\bibitem[Kubilius et~al.(2019)Kubilius, Schrimpf, Hong, Majaj, Rajalingham, Issa, Kar, Bashivan, Prescott-Roy, Schmidt, Nayebi, Bear, Yamins, and DiCarlo]{kubilius2019cornet}
Jonas Kubilius, Martin Schrimpf, Ha Hong, Najib~J. Majaj, Rishi Rajalingham, Elias~B. Issa, Kohitij Kar, Pouya Bashivan, Jonathan Prescott-Roy, Kailyn Schmidt, Aran Nayebi, Daniel Bear, Daniel L.~K. Yamins, and James~J. DiCarlo.
\newblock Brain-like object recognition with high-performing shallow recurrent {ANNs}.
\newblock In \emph{NeurIPS}, 2019.

\bibitem[Kwak et~al.(2026)Kwak, Tagliasacchi, Kagami, Ono, and Yi]{kwak2026solv3r}
Jeong-gi Kwak, Andrea Tagliasacchi, Sho Kagami, Yuki Ono, and Kwang~Moo Yi.
\newblock {Solv3R}: {3D} looped transformer as a multi-view solver.
\newblock \emph{arXiv preprint arXiv:2611.02857}, 2026.

\bibitem[Kwon et~al.(2026)Kwon, Bianchi, Wittke, Watine, Carrara, Ye, Weber, and Azevedo]{kwon2026fcdm}
Taesung Kwon, Lorenzo Bianchi, Lennart Wittke, Felix Watine, Fabio Carrara, Jong~Chul Ye, Romann Weber, and Vinicius Azevedo.
\newblock Reviving {ConvNeXt} for efficient convolutional diffusion models.
\newblock In \emph{CVPR}, 2026.

\bibitem[Kynk{\"a}{\"a}nniemi et~al.(2019)Kynk{\"a}{\"a}nniemi, Karras, Laine, Lehtinen, and Aila]{precrecall}
Tuomas Kynk{\"a}{\"a}nniemi, Tero Karras, Samuli Laine, Jaakko Lehtinen, and Timo Aila.
\newblock Improved precision and recall metric for assessing generative models.
\newblock In \emph{NeurIPS}, 2019.

\bibitem[Lan et~al.(2020)Lan, Chen, Goodman, Gimpel, Sharma, and Soricut]{lan2020albert}
Zhenzhong Lan, Mingda Chen, Sebastian Goodman, Kevin Gimpel, Piyush Sharma, and Radu Soricut.
\newblock {ALBERT}: A lite {BERT} for self-supervised learning of language representations.
\newblock In \emph{ICLR}, 2020.

\bibitem[Lee and Park(2027)]{lee2026softmor}
Sang~In Lee and Jihun Park.
\newblock Soft mixture-of-recursions: Going deeper with recursive vision transformers.
\newblock In \emph{WACV}, 2027.
\newblock Accepted for publication.

\bibitem[Leroux et~al.(2018)Leroux, Molchanov, Simoens, Dhoedt, Breuel, and Kautz]{leroux2018iamnn}
Sam Leroux, Pavlo Molchanov, Pieter Simoens, Bart Dhoedt, Thomas Breuel, and Jan Kautz.
\newblock {IamNN}: Iterative and adaptive mobile neural network for efficient image classification.
\newblock In \emph{ICLR Workshop}, 2018.

\bibitem[Liang and Hu(2015)]{liang2015rcnn}
Ming Liang and Xiaolin Hu.
\newblock Recurrent convolutional neural network for object recognition.
\newblock In \emph{CVPR}, 2015.

\bibitem[Liang et~al.(2026)Liang, Yu, Liu, Cun, and Shen]{liang2026loopdvr}
Sirui Liang, Xuanlong Yu, Longfei Liu, Xiaodong Cun, and Xi Shen.
\newblock {LoopDVR}: Looped transformer for efficient dense visual recognition.
\newblock \emph{arXiv preprint arXiv:2611.32067}, 2026.

\bibitem[Liao and Poggio(2016)]{liao2016bridging}
Qianli Liao and Tomaso Poggio.
\newblock Bridging the gaps between residual learning, recurrent neural networks and visual cortex.
\newblock \emph{arXiv preprint arXiv:1604.03640}, 2016.

\bibitem[Lin et~al.(2022)Lin, Prabhu, Merth, Mehta, Ranjan, Horton, and Rastegari]{lin2022spin}
Chien-Yu Lin, Anish Prabhu, Thomas Merth, Sachin Mehta, Anurag Ranjan, Maxwell Horton, and Mohammad Rastegari.
\newblock {SPIN}: An empirical evaluation on sharing parameters of isotropic networks.
\newblock In \emph{ECCV}, 2022.

\bibitem[Linsley et~al.(2018)Linsley, Kim, Veerabadran, Windolf, and Serre]{linsley2018hgru}
Drew Linsley, Junkyung Kim, Vijay Veerabadran, Charles Windolf, and Thomas Serre.
\newblock Learning long-range spatial dependencies with horizontal gated recurrent units.
\newblock In \emph{NeurIPS}, 2018.

\bibitem[Linsley et~al.(2020{\natexlab{a}})Linsley, Ashok, Govindarajan, Liu, and Serre]{linsley2020crbp}
Drew Linsley, Alekh~Karkada Ashok, Lakshmi~Narasimhan Govindarajan, Rex Liu, and Thomas Serre.
\newblock Stable and expressive recurrent vision models.
\newblock In \emph{NeurIPS}, 2020{\natexlab{a}}.

\bibitem[Linsley et~al.(2020{\natexlab{b}})Linsley, Kim, Ashok, and Serre]{linsley2020circuits}
Drew Linsley, Junkyung Kim, Alekh Ashok, and Thomas Serre.
\newblock Recurrent neural circuits for contour detection.
\newblock In \emph{ICLR}, 2020{\natexlab{b}}.

\bibitem[Lipman et~al.(2023)Lipman, Chen, Ben-Hamu, Nickel, and Le]{lipman2023flowmatching}
Yaron Lipman, Ricky T.~Q. Chen, Heli Ben-Hamu, Maximilian Nickel, and Matt Le.
\newblock Flow matching for generative modeling.
\newblock In \emph{ICLR}, 2023.

\bibitem[Liu et~al.(2022)Liu, Mao, Wu, Feichtenhofer, Darrell, and Xie]{liu2022convnext}
Zhuang Liu, Hanzi Mao, Chao-Yuan Wu, Christoph Feichtenhofer, Trevor Darrell, and Saining Xie.
\newblock A {ConvNet} for the 2020s.
\newblock In \emph{CVPR}, 2022.

\bibitem[Loshchilov and Hutter(2019)]{loshchilov2019adamw}
Ilya Loshchilov and Frank Hutter.
\newblock Decoupled weight decay regularization.
\newblock In \emph{ICLR}, 2019.

\bibitem[Luo et~al.(2016)Luo, Li, Urtasun, and Zemel]{luo2016effective}
Wenjie Luo, Yujia Li, Raquel Urtasun, and Richard Zemel.
\newblock Understanding the effective receptive field in deep convolutional neural networks.
\newblock In \emph{NeurIPS}, 2016.

\bibitem[Ma et~al.(2024)Ma, Goldstein, Albergo, Boffi, Vanden-Eijnden, and Xie]{sit}
Nanye Ma, Mark Goldstein, Michael~S. Albergo, Nicholas~M. Boffi, Eric Vanden-Eijnden, and Saining Xie.
\newblock {SiT}: Exploring flow and diffusion-based generative models with scalable interpolant transformers.
\newblock In \emph{ECCV}, 2024.

\bibitem[Marr and Poggio(1976)]{marr1976cooperative}
David Marr and Tomaso Poggio.
\newblock Cooperative computation of stereo disparity.
\newblock \emph{Science}, 194\penalty0 (4262), 1976.

\bibitem[Mazurek et~al.(2026)Mazurek, Presta, and Byra]{mazurek2026recursiveclip}
Szymon Mazurek, Alberto Presta, and Micha{\l} Byra.
\newblock Recursive {CLIP}: Vision-language distillation with looped transformer blocks.
\newblock \emph{arXiv preprint arXiv:2610.34563}, 2026.

\bibitem[McLeish et~al.(2026)McLeish, Li, Kirchenbauer, Kalra, Bartoldson, Kailkhura, Schwarzschild, Geiping, Goldstein, and Goldblum]{mcleish2025retrofitting}
Sean McLeish, Ang Li, John Kirchenbauer, Dayal~Singh Kalra, Brian~R. Bartoldson, Bhavya Kailkhura, Avi Schwarzschild, Jonas Geiping, Tom Goldstein, and Micah Goldblum.
\newblock Teaching pretrained language models to think deeper with retrofitted recurrence.
\newblock In \emph{COLM}, 2026.

\bibitem[Morcos et~al.(2018)Morcos, Barrett, Rabinowitz, and Botvinick]{morcos2018directions}
Ari~S. Morcos, David G.~T. Barrett, Neil~C. Rabinowitz, and Matthew Botvinick.
\newblock On the importance of single directions for generalization.
\newblock In \emph{ICLR}, 2018.

\bibitem[Movahedi et~al.(2026)Movahedi, Milovanovi{\'c}, Feigin, Theus, Hofmann, Boeva, Rusch, and Orvieto]{movahedi2026fprm}
Sajad Movahedi, Vera Milovanovi{\'c}, Shlomo~Libo Feigin, Alexander Theus, Thomas Hofmann, Valentina Boeva, T.~Konstantin Rusch, and Antonio Orvieto.
\newblock Fixed-point reasoners: Stable and adaptive deep looped transformers.
\newblock In \emph{NeurIPS}, 2026.

\bibitem[Mozer et~al.(2026)Mozer, Siddiqui, Sawyer, Sanyal, and Liu]{mozer2026recirculation}
Michael~C. Mozer, Shoaib~Ahmed Siddiqui, Danny Sawyer, Sunny Sanyal, and Rosanne Liu.
\newblock Recirculation.
\newblock \emph{arXiv preprint arXiv:2608.17981}, 2026.

\bibitem[Nayebi et~al.(2018)Nayebi, Bear, Kubilius, Kar, Ganguli, Sussillo, DiCarlo, and Yamins]{nayebi2018convrnn}
Aran Nayebi, Daniel Bear, Jonas Kubilius, Kohitij Kar, Surya Ganguli, David Sussillo, James~J. DiCarlo, and Daniel L.~K. Yamins.
\newblock Task-driven convolutional recurrent models of the visual system.
\newblock In \emph{NeurIPS}, 2018.

\bibitem[Oquab et~al.(2024)Oquab, Darcet, Moutakanni, Vo, Szafraniec, Khalidov, Fernandez, Haziza, Massa, El-Nouby, Assran, Ballas, Galuba, Howes, Huang, Li, Misra, Rabbat, Sharma, Synnaeve, Xu, J{\'e}gou, Mairal, Labatut, Joulin, and Bojanowski]{oquab2024dinov2}
Maxime Oquab, Timoth{\'e}e Darcet, Th{\'e}o Moutakanni, Huy~V. Vo, Marc Szafraniec, Vasil Khalidov, Pierre Fernandez, Daniel Haziza, Francisco Massa, Alaaeldin El-Nouby, Mahmoud Assran, Nicolas Ballas, Wojciech Galuba, Russell Howes, Po-Yao Huang, Shang-Wen Li, Ishan Misra, Michael Rabbat, Vasu Sharma, Gabriel Synnaeve, Hu Xu, Herv{\'e} J{\'e}gou, Julien Mairal, Patrick Labatut, Armand Joulin, and Piotr Bojanowski.
\newblock {DINOv2}: Learning robust visual features without supervision.
\newblock \emph{TMLR}, 2024.

\bibitem[Park and Rusch(2026)]{park2026qrr}
Sumin Park and T.~Konstantin Rusch.
\newblock Looped reasoning finishes earlier than you think.
\newblock \emph{arXiv preprint arXiv:2610.18174}, 2026.

\bibitem[Peebles and Xie(2023)]{peebles2023dit}
William Peebles and Saining Xie.
\newblock Scalable diffusion models with transformers.
\newblock In \emph{ICCV}, 2023.

\bibitem[Raghu et~al.(2021)Raghu, Unterthiner, Kornblith, Zhang, and Dosovitskiy]{raghu2021vision}
Maithra Raghu, Thomas Unterthiner, Simon Kornblith, Chiyuan Zhang, and Alexey Dosovitskiy.
\newblock Do vision transformers see like convolutional neural networks?
\newblock In \emph{NeurIPS}, 2021.

\bibitem[Roelfsema and Singer(1998)]{roelfsema1998detecting}
Pieter~R. Roelfsema and Wolf Singer.
\newblock Detecting connectedness.
\newblock \emph{Cereb. Cortex}, 8\penalty0 (5), 1998.

\bibitem[Rombach et~al.(2022)Rombach, Blattmann, Lorenz, Esser, and Ommer]{ldm}
Robin Rombach, Andreas Blattmann, Dominik Lorenz, Patrick Esser, and Bj{\"o}rn Ommer.
\newblock High-resolution image synthesis with latent diffusion models.
\newblock In \emph{CVPR}, 2022.

\bibitem[Rosenfeld and Pfaltz(1966)]{rosenfeld1966sequential}
Azriel Rosenfeld and John~L. Pfaltz.
\newblock Sequential operations in digital picture processing.
\newblock \emph{J. ACM}, 13\penalty0 (4), 1966.

\bibitem[Roy and Vetterli(2007)]{roy2007effectiverank}
Olivier Roy and Martin Vetterli.
\newblock The effective rank: A measure of effective dimensionality.
\newblock In \emph{EUSIPCO}, 2007.

\bibitem[Russakovsky et~al.(2015)Russakovsky, Deng, Su, Krause, Satheesh, Ma, Huang, Karpathy, Khosla, Bernstein, Berg, and Fei-Fei]{russakovsky2015imagenet}
Olga Russakovsky, Jia Deng, Hao Su, Jonathan Krause, Sanjeev Satheesh, Sean Ma, Zhiheng Huang, Andrej Karpathy, Aditya Khosla, Michael Bernstein, Alexander~C. Berg, and Li Fei-Fei.
\newblock {ImageNet} large scale visual recognition challenge.
\newblock \emph{IJCV}, 115\penalty0 (3), 2015.

\bibitem[Salimans et~al.(2016)Salimans, Goodfellow, Zaremba, Cheung, Radford, and Chen]{salimans2016improved}
Tim Salimans, Ian Goodfellow, Wojciech Zaremba, Vicki Cheung, Alec Radford, and Xi Chen.
\newblock Improved techniques for training {GANs}.
\newblock In \emph{NeurIPS}, 2016.

\bibitem[Saunshi et~al.(2025)Saunshi, Dikkala, Li, Kumar, and Reddi]{saunshi2025latent}
Nikunj Saunshi, Nishanth Dikkala, Zhiyuan Li, Sanjiv Kumar, and Sashank~J. Reddi.
\newblock Reasoning with latent thoughts: On the power of looped transformers.
\newblock In \emph{ICLR}, 2025.

\bibitem[Savarese and Maire(2019)]{savarese2019implicitly}
Pedro Savarese and Michael Maire.
\newblock Learning implicitly recurrent {CNNs} through parameter sharing.
\newblock In \emph{ICLR}, 2019.

\bibitem[Schroeder(2026)]{schroeder2026compact}
Michael Schroeder.
\newblock Where global context and weight sharing work in compact vision backbones.
\newblock \emph{arXiv preprint arXiv:2611.23446}, 2026.

\bibitem[Schwarzschild et~al.(2021)Schwarzschild, Borgnia, Gupta, Huang, Vishkin, Goldblum, and Goldstein]{schwarzschild2021can}
Avi Schwarzschild, Eitan Borgnia, Arjun Gupta, Furong Huang, Uzi Vishkin, Micah Goldblum, and Tom Goldstein.
\newblock Can you learn an algorithm? generalizing from easy to hard problems with recurrent networks.
\newblock In \emph{NeurIPS}, 2021.

\bibitem[Shah et~al.(2024)Shah, Bikshandi, Zhang, Thakkar, Ramani, and Dao]{shah2024flashattention3}
Jay Shah, Ganesh Bikshandi, Ying Zhang, Vijay Thakkar, Pradeep Ramani, and Tri Dao.
\newblock {FlashAttention-3}: Fast and accurate attention with asynchrony and low-precision.
\newblock In \emph{NeurIPS}, 2024.

\bibitem[Shen et~al.(2022)Shen, Liu, and Xing]{shen2022sret}
Zhiqiang Shen, Zechun Liu, and Eric Xing.
\newblock Sliced recursive transformer.
\newblock In \emph{ECCV}, 2022.

\bibitem[Shu et~al.(2026)Shu, Qiu, Zhu, Chen, Liu, and Yang]{shu2026loopvit}
Wen-Jie Shu, Xuerui Qiu, Rui-Jie Zhu, Harold~Haodong Chen, Yexin Liu, and Harry Yang.
\newblock {LoopViT}: Scaling visual {ARC} with looped transformers.
\newblock In \emph{Findings of ACL: EMNLP}. Association for Computational Linguistics, 2026.

\bibitem[Spoerer et~al.(2020)Spoerer, Kietzmann, Mehrer, Charest, and Kriegeskorte]{spoerer2020rcnn}
Courtney~J. Spoerer, Tim~C. Kietzmann, Johannes Mehrer, Ian Charest, and Nikolaus Kriegeskorte.
\newblock Recurrent neural networks can explain flexible trading of speed and accuracy in biological vision.
\newblock \emph{PLoS Comput. Biol.}, 16\penalty0 (10):\penalty0 e1008215, 2020.

\bibitem[Tai et~al.(2017)Tai, Yang, and Liu]{tai2017drrn}
Ying Tai, Jian Yang, and Xiaoming Liu.
\newblock Image super-resolution via deep recursive residual network.
\newblock In \emph{CVPR}, 2017.

\bibitem[Touvron et~al.(2021)Touvron, Cord, Douze, Massa, Sablayrolles, and J{\'e}gou]{touvron2021deit}
Hugo Touvron, Matthieu Cord, Matthijs Douze, Francisco Massa, Alexandre Sablayrolles, and Herv{\'e} J{\'e}gou.
\newblock Training data-efficient image transformers \& distillation through attention.
\newblock In \emph{ICML}, 2021.

\bibitem[Wang et~al.(2026{\natexlab{a}})Wang, Ren, Zhang, Neskovic, Bhattad, Xie, and Yuille]{wang2026vit5}
Feng Wang, Sucheng Ren, Tiezheng Zhang, Predrag Neskovic, Anand Bhattad, Cihang Xie, and Alan Yuille.
\newblock {ViT-5}: Vision transformers for the mid-2020s.
\newblock \emph{arXiv preprint arXiv:2602.08071}, 2026{\natexlab{a}}.

\bibitem[Wang et~al.(2026{\natexlab{b}})Wang, Wu, Zhao, Li, and Luo]{wang2026loopsight}
Zhaozhi Wang, Mingrui Wu, Jiaming Zhao, An-Syu Li, and Jun Luo.
\newblock {LoopSight}: Looped vision transformers with gated prediction memory.
\newblock \emph{arXiv preprint arXiv:2611.28575}, 2026{\natexlab{b}}.

\bibitem[Woo et~al.(2023)Woo, Debnath, Hu, Chen, Liu, Kweon, and Xie]{woo2023convnextv2}
Sanghyun Woo, Shoubhik Debnath, Ronghang Hu, Xinlei Chen, Zhuang Liu, In~So Kweon, and Saining Xie.
\newblock {ConvNeXt V2}: Co-designing and scaling {ConvNets} with masked autoencoders.
\newblock In \emph{CVPR}, 2023.

\bibitem[Yang et~al.(2026)Yang, Neskovic, Seheult, Han, Bhattad, Yuille, and Wang]{yang2026rats}
Timing Yang, Predrag Neskovic, Jansen Seheult, Wenchao Han, Anand Bhattad, Alan Yuille, and Feng Wang.
\newblock {RATS}! patches talk through registers: Emergent parts in register attention transformers.
\newblock In \emph{NeurIPS}, 2026.

\bibitem[Yun et~al.(2019)Yun, Han, Oh, Chun, Choe, and Yoo]{yun2019cutmix}
Sangdoo Yun, Dongyoon Han, Seong~Joon Oh, Sanghyuk Chun, Junsuk Choe, and Youngjoon Yoo.
\newblock {CutMix}: Regularization strategy to train strong classifiers with localizable features.
\newblock In \emph{ICCV}, 2019.

\bibitem[Zhang et~al.(2018)Zhang, Cisse, Dauphin, and Lopez-Paz]{zhang2018mixup}
Hongyi Zhang, Moustapha Cisse, Yann~N. Dauphin, and David Lopez-Paz.
\newblock {mixup}: Beyond empirical risk minimization.
\newblock In \emph{ICLR}, 2018.

\bibitem[Zhang et~al.(2024)Zhang, Zhou, Lu, Guo, Wang, Shen, and Qu]{zhang2024reproducibility}
Huijie Zhang, Jinfan Zhou, Yifu Lu, Minzhe Guo, Peng Wang, Liyue Shen, and Qing Qu.
\newblock The emergence of reproducibility and consistency in diffusion models.
\newblock In \emph{ICML}, 2024.

\bibitem[Zhu et~al.(2025)Zhu, Wang, Hua, Zhang, Li, Que, Wei, Wen, Yin, Xing, Li, Shi, Ma, Li, Kergan, Smith, Qu, Hui, Wu, Min, Huang, Zhou, Ye, Liu, Yang, Shi, Lin, Zhao, Cai, Zhang, Huang, Bengio, and Eshraghian]{zhu2025ouro}
Rui-Jie Zhu, Zixuan Wang, Kai Hua, Tianyu Zhang, Ziniu Li, Haoran Que, Boyi Wei, Zixin Wen, Fan Yin, He Xing, Lu Li, Jiajun Shi, Kaijing Ma, Shanda Li, Taylor Kergan, Andrew Smith, Xingwei Qu, Mude Hui, Bohong Wu, Qiyang Min, Hongzhi Huang, Xun Zhou, Wei Ye, Jiaheng Liu, Jian Yang, Yunfeng Shi, Chenghua Lin, Enduo Zhao, Tianle Cai, Ge Zhang, Wenhao Huang, Yoshua Bengio, and Jason Eshraghian.
\newblock Scaling latent reasoning via looped language models.
\newblock \emph{arXiv preprint arXiv:2510.25741}, 2025.

\end{thebibliography}
